\pdftrailerid{}
\documentclass[twoside,11pt]{article}
\PassOptionsToPackage{hyperfootnotes=false}{hyperref}
\usepackage[preprint,abbrvbib]{jmlr2e}
\usepackage[T1]{fontenc}
\usepackage{mathptmx,courier}
\usepackage{amsmath,amssymb,booktabs,tabularx,array,longtable}
\renewenvironment{proof}[1][Proof]
  {\par\noindent\textbf{#1.}\ }
  {\hfill\BlackBox\par\smallskip}
\hypersetup{hidelinks,pdftitle={Sharp Nucleus Probability Bounds: Algorithms, Hardness, and Certified LLM Sampling},pdfauthor={Yuha Song; Darshit Tarunkumar Shah}}
\ShortHeadings{Sharp Nucleus Probability Bounds}{Song and Shah}
\firstpageno{1}
\newcolumntype{Y}{>{\raggedright\arraybackslash}X}
\newcommand{\ind}{\mathbf{1}}
\begin{document}
\title{Sharp Nucleus Probability Bounds:\\
Algorithms, Hardness, and Certified LLM Sampling}
\author{\name Yuha Song\thanks{Yuha Song and Darshit Tarunkumar Shah share first authorship.} \email yuha@gatech.edu \\
\addr School of Computer Science, College of Computing\\
Georgia Institute of Technology
\AND
\name Darshit Tarunkumar Shah\footnotemark[1] \email dshah459@gatech.edu \\
\addr School of Mathematics, College of Sciences\\
Georgia Institute of Technology}
\maketitle
\begin{abstract}
How much of a nucleus sampler's output law can be certified before all output weights are known?
In nucleus sampling, the same uncertain weights determine the rank order,
the shortest prefix covering a fraction $\rho$ of total mass, and the
normalizer on that prefix. For positive independent rational intervals,
we compute every sharp lower token probability jointly in
$O(n\log(n+1))$ arithmetic and comparison operations using $O(n)$
storage. Minimizing the retained mass and maximizing the probability of a
specified universally retained fixed-mass token give NP-complete threshold
problems for every fixed rational $0<\rho<1$. For affine masses on a
supplied rational polytope, exact lower and upper probabilities are
polynomial-time computable when each candidate boundary has a bounded
number of unresolved rank comparisons. We distinguish continuous
probabilities from integer ticket counts and give exact sampling rules
under their respective randomness assumptions.
On 128 held-out full-vocabulary boxes, mean certificate time falls from
279.304 to 4.020 milliseconds. In complete CPU generation, sharing head
acquisition gives primary control-to-shared cost ratios of 1.044 for the
scalar screen and 1.471 for a dense sampler with the same target law.
The prespecified 1.05 gate fails. Across 12,604 recorded token steps,
the shared screen leaves only 0.01561\% of the ticket grid unassigned
on average. The singleton quality study establishes noninferiority to
the scalar screen under its fixed design. Noninferiority to the dense
and native controls remains unestablished.
\end{abstract}

\section{Introduction}
\label{sec:introduction}
Nucleus sampling retains the shortest decreasing-weight prefix that reaches a
specified fraction of the total mass, then samples from that prefix after
renormalization \citep{holtzman2020}. When a large language model (LLM) head is evaluated
approximately, certified intervals can describe the numerical uncertainty
remaining in its weights. A decoder that mixes two supplied probability
vectors instead produces a correlated family. In either case, an exact
certificate must account for the nucleus selected by each compatible input.
The object studied here is the sharp lower bound (infimum) of each token's
probability over that family, with the decoder and its tie rule held fixed.

\begin{figure}[tbp]
\centering
\includegraphics[width=\textwidth]{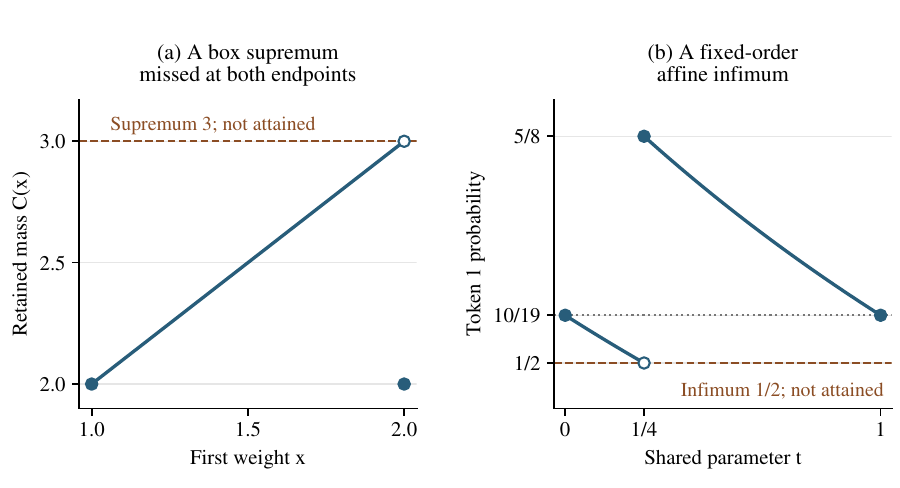}
\caption{Analytic three-token examples. (a) For $(x,1,1)$ at
$\rho=1/2$, the retained mass approaches $3$ and drops to $2$ at $x=2$.
(b) For $(2,1+4t/5,4/5)$ at $\rho=4/5$, the first token's probability
approaches $1/2$ as $t\uparrow1/4$ and jumps to $5/8$ at that boundary;
both endpoint probabilities are $10/19$. Open circles denote excluded
one-sided values and filled circles denote actual values.}
\label{fig:nucleus-boundaries}
\end{figure}

The same uncertain weights determine the order, coverage threshold and
retained denominator. Consequently, fixed order does not make endpoint
evaluation sufficient. At $\rho=1/2$, the family $(x,1,1)$ with
$1\le x\le2$ has retained mass $x+1$ for $x<2$, but retained mass $2$
at $x=2$. Its supremum is the unattained value $3$.
Figure~\ref{fig:nucleus-boundaries} also shows an affine family whose
first-token probability has an unattained infimum at an interior boundary.

\paragraph{Mathematical contributions.}
The main result computes all sharp lower token probabilities on a positive
independent rational box in $O(n\log(n+1))$ arithmetic and comparison
operations and $O(n)$ storage. Sharing feasible rank and boundary candidates
across coordinate restrictions avoids $n$ separate scalar optimizations.
The opposite exact threshold decisions are NP-complete at every fixed
rational $0<\rho<1$, already for a fixed-mass, universally retained token's
maximum probability. A separate oracle handles affine correlated families
with changing order and support in $O(n^2\log(n+1))$ operations, improving
to $O(n\log(n+1))$ when stable endpoint orders agree. Intermediate bit
lengths are polynomial; these are arithmetic, not bit-time, bounds.
Section~\ref{sec:boundary-polytope} extends the analysis to a supplied
mass polytope of arbitrary dimension. For each candidate boundary it
enumerates only the competitors whose order relative to that token can
change. Rounded affine hidden states can
produce $2^{p-3}$ support changes with fixed vocabulary and constant exact-logit
order at precision $p$ (Proposition~\ref{prop:rounded-affine-events}). This
limits explicit event enumeration without asserting trained-backbone
reachability or hardness of every implicit method.

Three extensions specify what these certificates mean for sampling.
Positive rational boxes approach the maximal $1-\rho$ gap between optimal
common mass and simultaneous agreement under one shared exponential field
(Corollary~\ref{cor:fixed-field-sharp-gap}). A phase-aware oracle computes
sharp output counts for a specified finite-grid inverse CDF without
enumerating tickets; continuous probability minima alone can miss these
counts. Finally, with fixed acquired masses and certified nucleus
containment, attainable prefix lengths characterize sharp bounds and law
identification. Feasibility and the cost of acquiring that information
remain separate obligations.

\paragraph{Computational and sampling consequences.}
The evaluation separates certificate computation, family information and
complete execution. The 128-box panel has exact vector agreement and a
69.485 ratio of scalar to joint mean certificate costs, including eight
adverse cells. The 32-mixture panel improves a stronger same-information
control in 26 cases. Neither result alone implies faster generation.
Earlier complete-cost studies lose to a strong cheap BF16 screen, whose
almost-saturated common mass leaves little residual work for a sharp
refinement to avoid.

We therefore change a cost paid at ordinary generation steps: several
requests share output-head weight loads while preserving each lane's
qualified $C_0$ computation and random-bit map. A new source-frozen study
executes fresh backbones and caches for three checkpoints, two workloads
and strong dense/native controls. The primary complete-cost ratios are
1.044494 against scalar $C_0$ and 1.470720 against batched dense P24E;
the first misses the predeclared 1.05 threshold. Native gains depend on
the workload: its primary descriptive interval crosses one, while the
Qwen/WikiText secondary ratio is 1.104680. These are CPU acquisition
results, not evidence of a sharp-only or GPU serving advantage.
A separate 256-article singleton panel measures strict correctness and
validity under a frozen two-percentage-point noninferiority margin.
All scalar/shared paths agree; neither secondary analysis establishes
dense/native noninferiority under that criterion.
Section~\ref{sec:discussion} distinguishes mathematical correspondence,
finite-frame inference, historical evidence gaps and remaining research
limits.

\section{Sharp Bounds on Independent Boxes}
\label{sec:sharp-core}

Let $\mathcal B=\prod_{j=1}^n[\ell_j,u_j]$, where
$n\ge1$, $0<\ell_j\le u_j$ are rational, and every real vector in the box
is feasible. Fix a rational $0<\rho\le1$ and distinct token identifiers.
Sort weights in decreasing order, breaking ties by increasing identifier.
The nucleus $N_\rho(w)$ is the shortest nonempty prefix with mass at least
$\rho Z(w)$, where $Z(w)=\sum_jw_j$. Define
\[
 C(w)=\sum_{j\in N_\rho(w)}w_j,\qquad
 P_i(w)=\frac{w_i\ind\{i\in N_\rho(w)\}}{C(w)}.
\]
Independence means Cartesian feasibility, not statistical independence
of logits. No probability law over completions is assumed.
For any nonempty $\mathcal F\subseteq\mathcal B$ using the same sampling
map, $\inf_{\mathcal B}P_i\le\inf_{\mathcal F}P_i$; box sharpness need
not be sharpness for a correlated or finite numerical family.

The algorithm also permits a fixed rational external mass $E\ge0$ that
enters coverage but is not ranked: the active nucleus reaches
$\rho(E+\sum_jw_j)$, and $C_E$ sums only its retained active weights.
Write $N_E(w)$ for this prefix and use
$P_i(w)=w_i\ind\{i\in N_E(w)\}/C_E(w)$ for its probabilities.
Every completion has a crossing exactly when
\begin{equation}
 (1-\rho)\sum_j\ell_j\ge\rho E.
 \label{eq:ext-admission}
\end{equation}
This follows by testing whether the full active prefix covers, whose
smallest mass is its lower-endpoint sum. Equality is allowed; $\rho=1$
forces $E=0$. The full-vocabulary problem has $E=0$ and $C_E=C$.
Appendix~\ref{sec:ext-saturation} proves when universally excluded
coordinates can be replaced exactly by such an external mass.

\begin{theorem}[Joint sharp probability bounds]
\label{thm:batch-lower}
\label{thm:sharp-upper}
For an admissible external instance, the scalar supremum
$M=\sup_{w\in\mathcal B}C_E(w)$ and all $n$ sharp floors
$c_i=\inf_{w\in\mathcal B}P_i(w)$ are computable exactly in
$O(n\log(n+1))$ arithmetic and comparison operations using $O(n)$ stored
numbers. The calculation identifies the universally retained set $J$.
Thus $J=\bigcap_{w\in\mathcal B}N_E(w)$.
For $i\in J$, let $\mathcal B_i$ fix $w_i=\ell_i$; then it computes
\begin{equation}
 M_i=\sup_{w\in\mathcal B_i}C_E(w),\qquad c_i=\ell_i/M_i.
 \label{eq:batch-floors}
\end{equation}
For $i\notin J$, $c_i=0$; no conditioned normalizer for such a token is
required. All values are rational and all intermediate encoding lengths
are polynomial in the rational input length. The operation bound is not
a bit-operation or hardware-latency bound. At $\rho=1$, $M=\sum_j u_j$
and $c_i=\ell_i/(\ell_i+\sum_{j\ne i}u_j)$.
\end{theorem}

The proof shares a linear-size candidate family across every
own-coordinate restriction. A single common denominator $M$ would give
only the possibly weaker floors $\ell_i/M$ for $i\in J$.
Independent scalar optimizations of the $M_i$ instead cost
$O(n^2\log(n+1))$ operations.

\subsection{Membership and own-coordinate monotonicity}
\label{sec:ext-membership-sweep}

For a token $i$, define its potential and forced predecessors at the
opposite own endpoints by
\[
 \begin{split}
 \mathcal U_i&=\{j\ne i:u_j>\ell_i
       \text{ or }(u_j=\ell_i\text{ and }j\prec i)\},\\
 \mathcal L_i&=\{j\ne i:\ell_j>u_i
       \text{ or }(\ell_j=u_i\text{ and }j\prec i)\},
 \end{split}
\]
where $j\prec i$ denotes the earlier original identifier.

\begin{proposition}[Exact membership]
\label{prop:ext-membership}
Token $i$ is retained at every completion exactly when
\begin{equation}
 (1-\rho)\sum_{j\in\mathcal U_i}u_j
 <\rho\left(E+\ell_i+\sum_{j\notin\mathcal U_i\cup\{i\}}\ell_j\right).
 \label{eq:ext-in}
\end{equation}
It is excluded at every completion exactly when
\begin{equation}
 (1-\rho)\sum_{j\in\mathcal L_i}\ell_j
 \ge\rho\left(E+u_i+
       \sum_{j\notin\mathcal L_i\cup\{i\}}\min\{u_j,u_i\}\right).
 \label{eq:ext-out}
\end{equation}
All flags are computed in $O(n\log(n+1))$ arithmetic/comparison
operations and $O(n)$ storage.
\end{proposition}
\begin{proof}
With preceding mass $P$ and own-plus-following active mass $R$, retention
means $(1-\rho)P<\rho(E+R)$. Its worst gap occurs at $w_i=\ell_i$,
potential predecessors at upper endpoints, and all other coordinates at
lower endpoints, giving \eqref{eq:ext-in}. Increasing $w_i$, or moving a
coordinate from before $i$ to after it, improves this gap.

For possible retention, $w_i=u_i$ is most favorable. Forced predecessors
contribute at least their lower endpoints; a nonforced follower contributes
at most $\min\{u_j,u_i\}$. Moving a nonforced token before $i$ worsens
the gap, proving sufficiency of \eqref{eq:ext-out}. If that inequality
fails, set forced predecessors to lower endpoints and other coordinates
to these capped upper values. Any nonforced earlier-ID token tied at
$u_i$ has lower endpoint strictly below $u_i$; lower it slightly.
The strict slack survives finitely many such perturbations and yields
a retained completion. This proves necessity, including identifier ties.

Sort upper endpoints by decreasing value and increasing ID, storing
upper and lower prefix sums. Queries at $(\ell_i,\mathrm{ID}_i)$ give
the sums over $\mathcal U_i$, subtracting the self-entry when present.
Sorting lower endpoints similarly gives $|\mathcal L_i|$ and its lower
sum. The remaining capped sum is
$S_u(t)=\sum_{u_j\le t}u_j+t\#\{j:u_j>t\}$, and the right side of
\eqref{eq:ext-out} equals $\rho(E+S_u(u_i)-|\mathcal L_i|u_i)$.
Capped sums include the entire equality block; predecessor queries
include only its earlier IDs. Prefix queries give the stated bounds.
\end{proof}

\begin{corollary}[Own-coordinate reduction]
\label{cor:sharp-probability-floor}
For fixed companion weights, $P_i$ is nondecreasing in $w_i$.
Consequently the floors have the form \eqref{eq:batch-floors} for
$i\in J$, and zero otherwise, even if a positive infimum is unattained.
\end{corollary}
\begin{proof}
Sort the companions once, with prefix sums $B_0=0,\ldots,B_{n-1}=T$.
Let $m(t)$ count those preceding $i$ at own weight $t$, including the
identifier rule. Retention means $B_{m(t)}<\rho(E+T+t)$ and persists
as $t$ increases. When retained, its companions are the first
\begin{equation}
 s(t)=\max\left\{m(t),\min\{s:B_s\ge\rho(E+T)-(1-\rho)t\}\right\}
 \label{eq:sharp-own-coordinate}
\end{equation}
entries; the inner minimum is zero at a nonpositive threshold.
Admission makes it attainable. Both terms decrease weakly with $t$,
so $t/(t+B_{s(t)})$ is nondecreasing, also across entry from zero.
Universal retention thus permits fixing $t=\ell_i$ and maximizing its
positive denominator. A single excluding completion instead gives floor zero.
\end{proof}

\subsection{A common scalar candidate family}
\label{sec:upper-candidates}
\label{sec:sharp-rank}
\label{sec:batch-rank}

Assume $\rho<1$ and put $\eta=\rho/(1-\rho)$. Ties do not change scalar
prefix masses, so they can be reordered while optimizing $C_E$; named
membership still uses the prescribed IDs. A sorted prefix with boundary
weight $t$ and preceding mass $P$ ends no later than the actual crossing
exactly when $P<\rho(E+\sum_jw_j)$. Therefore
\begin{equation}
 M=\sup\{P+t:\text{sorted prefix at a completion in }\mathcal B,
                         \ P<\rho(E+\textstyle\sum_jw_j)\}.
 \label{eq:sharp-prefix-supremum}
\end{equation}
The prefix need not itself cover: extending a noncovering prefix to the
actual nucleus only increases its mass. This removal of coverage is
valid for the global supremum, not for testing a specified nucleus.

Let $\ell_{(r)},u_{(r)}$ be the $r$th largest lower and upper endpoints.
A length-$r$ prefix can have boundary score $t$ exactly on
$[\ell_{(r)},u_{(r)}]$: at most $r-1$ lower endpoints exceed $t$, and
at least $r$ upper endpoints reach it. Let $A_r(t)$ be the largest such
prefix mass before the predecessor-threshold condition. Its predecessor
weights take upper endpoints and include all $\ell_j>t$.

\begin{lemma}[Monotone rank objective]
\label{lem:batch-rank-monotone}
On its rank domain, $A_r(t)$ is nondecreasing. The strictly feasible
scores are precisely those with $\Phi_r(t)>0$, where
\begin{align}
 K_r(t)&=\eta\left[E+\sum_j\min(u_j,t)-(r-1)t\right],
 \label{eq:batch-rank-cap}\\
 \Phi_r(t)&=\rho\left[E+\sum_j\min(u_j,t)\right]
 -(1-\rho)\sum_j(\ell_j-t)_+-(r-1)t.
 \label{eq:batch-rank-phi}
\end{align}
At such a score the sharp prefix-mass supremum is
\begin{equation}
 f_r(t)=\min\{A_r(t),t+K_r(t)\}.
 \label{eq:batch-rank-objective}
\end{equation}
It is nondecreasing over the feasible interval.
\end{lemma}
\begin{proof}
Raise a capacity-maximizing prefix boundary from $t_1$ to $t_2>t_1$.
Replace every selected token whose upper endpoint is below $t_2$ by
an unselected token reaching $t_2$. Enough replacements exist; each
has lower endpoint at most $t_1$, since otherwise it was already forced
into the original prefix. Keep the old boundary if it reaches $t_2$,
or use a replacement as boundary; give other replacements upper weights.
Forced predecessors are preserved, every replaced mass is no smaller,
and unselected tokens can remain at or below $t_2$. Thus $A_r$ cannot
decrease, including tied and degenerate intervals.

The smallest predecessor mass is
$L_r(t)=\sum_j(\ell_j-t)_++(r-1)t$; the largest remaining mass,
including the boundary and $E$, is
$E+\sum_j\min(u_j,t)-(r-1)t$. These values do not depend on the
chosen optional predecessors. Their independent continuous ranges
therefore give strict feasibility $L_r<K_r$, equivalent to $\Phi_r>0$,
and the objective \eqref{eq:batch-rank-objective}, possibly as a limit.
The continuous concave function $\Phi_r$ has an interval as its positive
set. On each open endpoint cell in the rank domain,
\[
 \frac{d}{dt}(t+K_r(t))=
 \frac{\rho\#\{j:u_j>t\}+1-\rho r}{1-\rho}\ge\frac1{1-\rho}>0.
\]
Together with continuity and the monotonicity of $A_r$, this proves the claim.
\end{proof}

Thus each rank contributes its upper endpoint if strictly feasible,
or a right feasibility root approached from the left. A singleton
rank domain contributes only under strict feasibility; a zero-only
tangency contributes nothing. Under a cutoff $t\le x$, the exact
score $x$ is the only additional endpoint.

Write $S_r$ for the sum of the $r$ largest upper endpoints, $S_0=0$,
and $U=S_n$. At $t_r=u_{(r)}$, the forced predecessors fit into the
largest $r-1$ upper endpoints, and tied endpoints complete the prefix.
Its capacity is $S_r$. Retain the point
\begin{equation}
 (t_r,a_r,b_r)=
 (u_{(r)},S_r,u_{(r)}+\eta(E+U-S_{r-1}))
 \label{eq:batch-upper-point}
\end{equation}
only if $\Phi_r(t_r)>0$; it contributes $\min(a_r,b_r)$.
A zero-feasibility endpoint is handled only through an admitted left limit.

\paragraph{One dominant root per open endpoint cell.}
\label{sec:sharp-interior}
Write $\rho=p/q$, $s=q-p$. On a cell $(L,R)$ between consecutive
distinct endpoints, designate any straddling interval as boundary;
if none exists, there is no candidate. Let $A$ be the lower sum of
forced predecessors, $B$ the upper sum of forced followers, and $m$
the number of other straddlers. With $k$ optional predecessors,
strict feasibility reduces to
\begin{equation}
 d_kt<c,\qquad c=p(E+B)-sA,\qquad d_k=qk-p(m+1).
 \label{eq:batch-root-condition}
\end{equation}
A right root with a feasible left side must satisfy
\begin{equation}
 c>0,\quad d_k>0,\quad 0\le k\le m,\quad
 L<t_k=c/d_k\le R.
 \label{eq:batch-root-admission}
\end{equation}
There the predecessor minimum equals its cap, so its limiting prefix
mass is $v_k=A+(k+1)t_k$; upper capacities are no smaller.
Neither boundary identity nor predecessor upper endpoints enter this
value. For successive positive denominators,
\[
 \frac{k+2}{d_{k+1}}-\frac{k+1}{d_k}
 =-\frac{p(m+1)+q}{d_kd_{k+1}}<0.
\]
Only the smallest admitted $k$ can maximize the value in the cell.
It is obtained from
\begin{equation}
 k_0=\left\lceil\frac{c+p(m+1)R}{qR}\right\rceil,
 \qquad v_{k_0}=A+(k_0+1)c/d_{k_0},
 \label{eq:sharp-root-index}
\end{equation}
followed by every guard in \eqref{eq:batch-root-admission}. If its root
is at or below $L$, all later roots are too. The strict left bound and
positive slope exclude closure-only points; a root at $R$ remains valid
as a left limit even when its exact score is infeasible.

These limits have explicit feasible witnesses. Set forced predecessors
to their lower endpoints, forced followers to their upper endpoints,
and all $m+1$ straddlers to $t<t_k$ in the same open cell. The coverage
threshold exceeds the mass $A+kt$ preceding the boundary by
$(c-d_kt)/q$. Sufficiently near $t_k$ this gap lies strictly between
$0$ and $t$, so the actual nucleus has mass $A+(k+1)t\to v_k$.
Stable identifiers select the boundary within the tied straddlers
without changing this scalar mass. Thus a root value is certified by
nearby completions, not by evaluating the discontinuous nucleus at the root.

Sorting endpoints and forming prefix sums permits all $n$ upper-rank
tests in $O(n\log(n+1))$ operations. A sweep maintains the forced sums
and straddler count over at most $2n-1$ open cells, keeping at most one
root per cell. The maximum of these root and upper-point values is
$M$, by the rank argument. This proves the scalar part of
Theorem~\ref{thm:batch-lower}; the shared probability computation follows.

\subsection{Sharing the candidates across all token restrictions}
\label{sec:batch-lower}
\label{sec:batch-candidates}

Fix $i\in J$ and set $\Delta_i=u_i-\ell_i$. Every nucleus in
$\mathcal B_i$ contains $i$, so its boundary is at most $\ell_i$.
The supremum representation \eqref{eq:sharp-prefix-supremum} can be
restricted to prefixes containing $i$: all true nuclei remain, and no
admitted prefix exceeds its completion's true nucleus mass.

Below $\ell_i$, token $i$ is a forced predecessor. Conditioning reduces
only its upper capacity, by $\Delta_i$; the predecessor minima, follower
masses and strict feasibility are unchanged. An upper-rank point with
$t_r<\ell_i$ consequently contributes
\begin{equation}
 \min\{a_r-\Delta_i,b_r\}.
 \label{eq:batch-shifted-point}
\end{equation}
Indeed, $i$ remains among the largest $r$ upper endpoints and its sum
decreases by exactly $\Delta_i$. No new upper endpoint below $\ell_i$
is created. A root at $t\le\ell_i$ is approached in a cell where $i$
is forced, so its value is unchanged. Because $\ell_i$ is an original
endpoint, its cutoff includes an entire original open cell or none;
the one-root dominance is therefore shared by all queries.

\paragraph{The exact own endpoint.}
\label{sec:batch-queries}
\label{sec:sharp-fixed-score}
At $t=\ell_i$, scalar tie invariance permits using $i$ as boundary.
More generally fix a boundary token $b$ at score $t$ in its interval.
Among other tokens let $F=\{j:\ell_j>t\}$, $G=\{j:u_j<t\}$, and
$H=\{j:\ell_j\le t\le u_j\}\setminus\{b\}$. Put
$A=\sum_F\ell_j$, $U_F=\sum_Fu_j$, $B=\sum_Gu_j$, $m=|H|$, and
let $h_k$ sum the $k$ largest upper endpoints in $H$, with $h_0=0$.
For $k$ optional predecessors define
\begin{equation}
 L_k=A+kt,\quad U_k=U_F+h_k,\quad
 K_k=\eta\{E+B+(m-k+1)t\}.
 \label{eq:sharp-fixed-quantities}
\end{equation}

\begin{lemma}[Fixed-score query]
\label{lem:sharp-fixed-score}
A candidate exists exactly when $L_k<K_k$; its sharp mass supremum is
$t+\min(U_k,K_k)$.
\end{lemma}
\begin{proof}
For a selected optional $k$-subset, predecessor mass fills the interval
from $A+kt$ to its upper capacity. Optional followers can all equal
$t$, maximizing the remaining mass and giving cap $K_k$. Thus strict
feasibility is exactly $L_k<K_k$. Only capacity depends on the subset,
so its largest $k$ upper endpoints are optimal. Equality at the cap
may require a limit.
\end{proof}

Strictly feasible counts form an initial segment ending at $k_{\max}$,
the largest $k\in\{0,\ldots,m\}$ satisfying
\begin{equation}
 qt k<p\{E+B+(m+1)t\}-sA.
 \label{eq:batch-own-feasibility}
\end{equation}
An empty segment contributes nothing. Otherwise set
$j_*=\max(\{k:0\le k\le k_{\max},\ U_k\le K_k\}\cup\{-1\})$.
Since $U_k$ increases and $K_k$ decreases, evaluate only
$\{j_*,j_*+1\}\cap\{0,\ldots,k_{\max}\}$; this also covers a
missing crossing or a boundary optimum. The crossing test is
\begin{equation}
 s h_k+ptk\le p\{E+B+(m+1)t\}-sU_F.
 \label{eq:sharp-crossing-search}
\end{equation}
This weak crossing test is separate from strict feasibility.

Use a balanced tree with one leaf per token in decreasing upper-endpoint
order, even at repeated scores. Each node stores active count and upper
sum. In the crossing query, descend once while retaining the consumed
prefix count and sum: consume an entire left subtree and continue right
only when its cumulative count is at most $k_{\max}$ and
\eqref{eq:sharp-crossing-search} still holds; otherwise descend left.
Each active leaf has positive cost $su_j+pt$, so admissible prefixes
form an initial segment and a skipped high leaf cannot be bypassed.
One path finds the crossing, and at most two count-indexed prefix queries
evaluate the neighboring objectives. Endpoint starts are processed
before queries, and ends afterward. Thus closed and zero-width intervals
are active at their exact scores; a queried token is removed and restored
once. Each operation costs $O(\log(n+1))$.

\paragraph{Offline dominance queries.}
For a common point $(t,a,b)$ put $z=a-b$. The shifted objective is
$a-\Delta$ for $z\le\Delta$ and $b$ for $z\ge\Delta$.
Process lower endpoints increasingly, inserting precisely the points
with $t<\ell_i$. A prefix-maximum tree for $a$ on compressed $z$
coordinates and a reversed tree for $b$ return
\begin{equation}
 \max\left\{\max_{z\le\Delta_i}a-\Delta_i,
             \max_{z\ge\Delta_i}b\right\}.
 \label{eq:batch-dominance-query}
\end{equation}
Empty sets contribute nothing; equality gives the same value in both
queries. A separate sorted prefix maximum includes root values at
$t\le\ell_i$. The maximum of the two point queries, the root maximum,
and the exact own-endpoint query equals $M_i$. The strict point cutoff
requires $i$ to be a forced predecessor; the weak root cutoff admits
the left limit at its own endpoint.

\begin{proof}[Completion of Theorem~\ref{thm:batch-lower}]
Proposition~\ref{prop:ext-membership} computes $J$, and
Corollary~\ref{cor:sharp-probability-floor} reduces positive floors to
the $M_i$. For each conditioned rank, the monotone objective reaches
its supremum at an upper endpoint, a right feasibility root, or its
cutoff $\ell_i$. The preceding three query types exhaust exactly these
possibilities. There are $O(n)$ endpoint events, points, roots and own
queries. Sorting, tree updates and queries take
$O(n\log(n+1))$ operations; all structures have linear size.
The integer indices in \eqref{eq:sharp-root-index} and
\eqref{eq:batch-own-feasibility} can be selected by binary search on
their monotone inequalities, within the same bound, without unit-cost
floor or ceiling primitives.

For encoding lengths, multiply endpoints and $E$ by the product of
their denominators. Its bit length is at most the summed denominator
lengths. Trees contain integer counts and sums; each candidate or
dominance key uses only a constant-depth expression in these sums,
$p,q$, endpoints and indices bounded by $n$. Maxima select existing
fractions instead of summing candidate denominators. All intermediate
lengths are consequently polynomial, giving polynomial bit time under
standard exact arithmetic, but not the displayed arithmetic-operation
bound in bit time. At $\rho=1$, admission forces $E=0$ and all weights
are retained, yielding the stated direct formulas.
\end{proof}

The shared-root construction uses original lower endpoints as cutoffs.
It does not support arbitrary interior cutoffs on an unchanged event
set: such a cutoff can exclude the dominant root while including a
smaller root in the same cell. After rational coordinate revelations,
a fresh batch call on the conditioned box is valid. Similarly, tokens
that become sure only on an external upper slice can strengthen its
denominator bound but cannot become original output atoms without an
original-membership certificate.

\paragraph{A selected query without the all-coordinate sweep.}
\label{sec:selected-query}
Once both endpoint orders are available, one universally retained
coordinate can use three linear scans: the upper-rank records with
$t_r<\ell_i$ and values \eqref{eq:batch-shifted-point}; all feasible
own-endpoint ranks at $\ell_i$; and the dominant root records with
$t\le\ell_i$. Their maximum is $M_i$ by the same decomposition.
Repeated upper scores retain their distinct rank records. A merge of
the endpoint orders maintains the forced sums and counts, so the scans
need $O(n)$ rational-arithmetic and integer-quotient operations and
$O(n)$ stored numbers, without count/sum or dominance trees. The
integer quotients select root and own-endpoint rank indices; their bit
cost is not constant. Acquiring a missing endpoint order still costs
$O(n\log(n+1))$ comparisons. Repeating this query for every coordinate
does not improve the joint algorithm's bound.

\subsection{The opposite complexity boundary}
\label{sec:opposite-extrema}
\label{sec:sharp-scope}

\begin{theorem}[Opposite exact decisions]
\label{thm:sharp-hardness}
On a positive independent continuous box with $E=0$, $C$ attains its
minimum. For every fixed rational $0<\rho<1$, deciding whether
$\min C$ is at most a supplied rational threshold is NP-complete.
For a specified known fixed-mass, universally retained token, deciding
whether its maximum probability is at least a supplied rational threshold
is also NP-complete. These reductions from
\textup{\textsc{Partition}} establish neither strong nor approximation hardness.
\end{theorem}

Appendix~\ref{sec:sharp-attainment} gives the complete reduction and
polynomial-length certificates. For the anchor of fixed mass $h$,
its attained maximum is $h/\min C$. This unrestricted reciprocal formula
is not asserted for a token that can be excluded. The hardness concerns
the moving coverage crossing: fixed top-$k$ retained mass instead has
minimum equal to the sum of the $k$ largest lower endpoints, and at
$\rho=1$ both normalizer extrema are endpoint sums.
When every completion has one stable order, prefix formulas compute
the minimum in linear time and all upper probabilities in
$O(n\log(n+1))$ time in the arithmetic/comparison model
(Appendix~\ref{sec:sharp-ordered-regime}). This does not claim that
uncertain order makes every instance hard.

Suprema and infima must remain distinct from maxima and minima.
At $\rho=1/2$, $(x,1,1)$ for $1\le x\le2$ has $C=x+1$ below $2$
and $C=2$ at $x=2$. The continuous supremum $3$ is unattained, whereas
the two-point carrier $x\in\{1,2\}$ has maximum $2$.
On $\{3\}\times[1,2]\times\{1\}\times\{1\}$ at $\rho=7/10$,
the first token is universally retained; its retained denominator is
$4+x$ for $x<5/3$ and $3+x$ for $x\ge5/3$. Its positive probability
floor $9/17$ is therefore also unattained. Finite-carrier or actual-head
sharpness requires a separate feasible-family argument.

\section{Exact Bounds for Correlated Families}
\label{sec:affine-family}

A coordinate box may discard relations that determine the retained
support. An affine family permits exact joint optimization even when
that support changes. Fix an integer $m\ge1$ and rational
$0<\rho\le1$, and let
\[
 w_i(t)=a_i+b_it,\quad t\in[0,1],\quad a_i>0,\quad a_i+b_i>0,
 \qquad i=1,\ldots,m,
\]
with rational coefficients and fixed distinct original token identifiers.
An optional rational affine external mass $E(t)=e_0+e_1t$ is nonnegative at
both endpoints. Put $Z(t)=E(t)+\sum_iw_i(t)$ and assume
\begin{equation}
 \sum_iw_i(s)\ge\rho Z(s),\qquad s\in\{0,1\}.
 \label{eq:affine-admission}
\end{equation}
The affine difference is then nonnegative throughout the interval.
External mass contributes to coverage but is neither ranked nor included
in the retained normalizer $C(t)$. The stable nucleus has cardinality
$k(t)$ and probabilities
$P_i(t)=w_i(t)\ind\{i\in N_\rho(t)\}/C(t)$.
When $\rho=1$, admission forces $E\equiv0$ and every active token is
retained; the event construction below still applies.

\begin{theorem}[Joint affine-family oracle]
\label{thm:affine-joint}
All sharp floors $c_i^{\rm aff}=\inf_{t\in[0,1]}P_i(t)$ and the
universally retained set can be computed exactly in
$O(m^2\log(m+1))$ arithmetic and comparison operations, using
$O(m^2)$ stored numbers. Intermediate bit lengths are polynomial in
the rational input encoding. If the two endpoint vectors have the same
stable total order, the bounds improve to $O(m\log(m+1))$ operations
and $O(m)$ stored numbers. In either case the nucleus may change and
the infima may be unattained.
\end{theorem}

The event count is smaller than a separate optimization for every token
would suggest. The sum $T_r(t)$ of the $r$ largest active masses is a
maximum of affine subset sums. Thus $T_r(t)-\rho Z(t)$ is convex, and
\begin{equation}
 \{t:k(t)>r\}=\{t:T_r(t)-\rho Z(t)<0\},\qquad
 k(t)=1+\sum_{r=1}^{m-1}\ind\{T_r(t)-\rho Z(t)<0\}.
 \label{eq:affine-cardinality}
\end{equation}
Each strict negative set is an interval, so there are at most
$2(m-1)$ unit cardinality changes. Together with at most
$\binom m2$ nonparallel rank crossings, these changes give
$O(m^2)$ exact-event and one-sided normalizer records $(t,C)$.
On every open piece of constant support, a retained probability is a
ratio of affine functions with derivative of constant sign. Consequently,
for a universally retained token,
\begin{equation}
 c_i^{\rm aff}=\min_{(t,C)}\{a_i/C+b_it/C\}.
 \label{eq:affine-common-envelope}
\end{equation}
The shared lower envelope of the lines $1/C+(t/C)\lambda$, queried at
$\lambda=b_i/a_i$, evaluates all coordinates without scanning every
record for every token. Convexity and line envelopes are standard
tools~\citep{boyd2004convex,basch1999mobile}; the result concerns the
complete nucleus event family and its joint oracle. Appendix~\ref{sec:affine-proof}
proves completeness, simultaneous ties, one-sided limits, membership,
encoding bounds and the faster common-order case.

\paragraph{Correlation and interior events.}
At $\rho=1/2$, the segment joining $(2,1)$ and $(6,3)$ always retains
token 1 alone. Its coordinate hull also permits $(2,3)$, which retains
token 2 alone. The common submeasure masses are respectively 1 and 0:
correlation information can strictly improve the certificate. Conversely,
fixed order does not make endpoints sufficient. Figure~\ref{fig:nucleus-boundaries}
shows an affine family whose token-1 infimum is $1/2$ at an interior
one-sided limit, although both endpoint values are $10/19$.

\paragraph{Compression and interpretation.}
If a certified set $A$ contains every nucleus, replace its complement
by $E(t)=\sum_{j\notin A}w_j(t)$ and retain original identifiers.
Every omitted token lies after the true boundary at each parameter,
so the active prefix, original coverage threshold and output
probabilities remain unchanged. A possible set certified for the
coordinate hull suffices; a finite observed union of supports does not.
The family can also represent an explicitly specified mixture
$(1-t)p^{(0)}+tp^{(1)}$ of two positive rational laws. A mixture of two
temperature endpoints is affine, whereas continuously varying
temperature is generally nonlinear. Application to an uncertain
numerical head requires a separate containment proof. A finite-grid
sampler also requires optimization of its numerical output law;
Section~\ref{sec:finite-grid-affine} handles the additional CDF phases.

\paragraph{Rounded hidden families have a different event boundary.}
Affine hidden states need not yield affine masses. More strongly,
Proposition~\ref{prop:rounded-affine-events} constructs a fixed two-dimensional
head with constant exact-logit order but at least $2^{p-3}$ nucleus-support
changes on a $p$-bit stored-input grid. At P24E precision and $\rho=9/10$,
this gives $2^{21}$ changes. This bounds the output size of explicit event
enumeration; it neither rules out implicit algorithms nor asserts
reachability by a trained backbone.

\subsection{Controls Using the Same Affine Information}
\label{sec:affine-controls}

The evaluated common-order families have a constant full total $Z_0$
and no external mass. Let $\pi$ be their order,
$k_{\min}=\min\{k(0),k(1)\}$, and
$I=\{\pi_1,\ldots,\pi_{k_{\min}}\}$. Appendix~\ref{sec:affine-proof}
shows that $I$ is the universal prefix. Put
$\underline w_i=\min\{w_i(0),w_i(1)\}$ and
$D_{\max}=\max_{(t,C)}C=\sup_tC(t)$. For $i\in I$,
\[
 c_i^{\rm total}=\underline w_i/Z_0,\qquad
 c_i^{\rm shared}=\underline w_i/D_{\max},\qquad
 0\le c_i^{\rm total}\le c_i^{\rm shared}\le c_i^{\rm aff}.
\]
The equality defining $D_{\max}$ follows because $C$ is affine on
every open support piece. Computing it uses the complete event records;
this control has no independent claim to a cheap implementation.

Shortest-prefix coverage gives
$C(t)-w_{\pi_{k(t)}}(t)<\rho Z_0$. Since $k(t)\ge k_{\min}$,
\[
 C(t)\le B(t):=\min\{Z_0,\rho Z_0+w_{\pi_{k_{\min}}}(t)\},
 \qquad c_i^{\rm over}=\inf_{t\in[0,1]}w_i(t)/B(t)\le c_i^{\rm aff}.
\]
The denominator has at most two affine pieces. Constant-sign
derivatives show that $c_i^{\rm over}$ requires only the endpoints
and the internal cap-crossing, when present. Set all these controls
to zero outside $I$. The strongest reported coordinate control is
\begin{equation}
 c_i^{H}=\max\{c_i^{\rm box},c_i^{\rm shared},c_i^{\rm over}\}
 \le c_i^{\rm aff},
 \label{eq:affine-control}
\end{equation}
where $c_i^{\rm box}$ is the sharp coordinate-hull floor.
This separates gains from correlated information from gains beyond
standard bounds using that same information.

\subsection{A Family from Acquired Aggregate Information}
\label{sec:aggregate-family}

Additional information can refine a box without identifying a complete
head. Let $A$ and $J$ be the possible and universal sets certified for
the original full-vocabulary box. Exact dots satisfy
$D_i\in[L_i,U_i]$. After selecting $A$ from that screen, acquire
$S_A=\sum_{i\in A}D_i$ through the exact aggregate row
$\sum_{i\in A}W_i$. For each $i\in A$, let $q_i$ be a nondecreasing
affine envelope with rational coefficients, $q_i(L_i)\ge\ell_i$ and
$w_i\le q_i(D_i)$.
Appendix~\ref{sec:aggregate-rounding} constructs such an envelope with
the necessary rounding padding.

Define the containing mass family $\mathcal G$ by projecting
\begin{equation}
 L_i\le x_i\le U_i,\quad \ell_i\le m_i\le u_i,\quad
 m_i\le q_i(x_i),\quad \sum_{i\in A}x_i=S_A.
 \label{eq:aggregate-family}
\end{equation}
Coordinates outside $A$ retain their original intervals and their
contribution to the coverage threshold. Let
$R=S_A-\sum_{i\in A}L_i$ and require
$0\le R\le\sum_{i\in A}(U_i-L_i)$.

\begin{proposition}[Aggregate-family certificate]
\label{prop:aggregate-family-certificate}
The family $\mathcal G$ is nonempty, compact and contains the actual
rounded head. For $i\in J$, put
\[
 M_{-i}=\max_{m\in\mathcal G}\sum_{j\in A\setminus\{i\}}m_j,
 \qquad \gamma_i=\frac{\ell_i}{\ell_i+M_{-i}}.
\]
Then $\gamma_i\le\inf_{m\in\mathcal G}P_m(i)$. If $A$ is the fixed
nucleus throughout the original box, equality holds and is attained.
Every $M_{-i}$ is a continuous resource-allocation problem with an
exact greedy solution.
\end{proposition}
\begin{proof}
The resource constraint admits a dot assignment, and every such
assignment admits $m_i=\ell_i$ because $q_i$ is nondecreasing and
$q_i(L_i)\ge\ell_i$. Closed bounded linear constraints give compactness.
The actual dots and masses satisfy all constraints. Original membership
certificates hold throughout this subfamily, so
\[
 P_m(i)\ge
 \frac{m_i}{m_i+\sum_{j\in A\setminus\{i\}}m_j}
 \ge\frac{\ell_i}{\ell_i+M_{-i}}.
\]
With fixed support $A$, choose a maximizing assignment and lower
$m_i$ to $\ell_i$ while retaining its dot variable. Feasibility is
preserved and the displayed bound is attained.

For the optimization write $r_j=U_j-L_j$, $t_j=x_j-L_j$,
and let $s_j\ge0$ be the slope of $q_j$. Define
\[
 \beta_j=\min\{u_j,q_j(L_j)\},\qquad
 \kappa_j=
 \begin{cases}
 [\min\{u_j,q_j(U_j)\}-\beta_j]/s_j,&s_j>0,\\
 0,&s_j=0 .
 \end{cases}
\]
Then $0\le\kappa_j\le r_j$ and the largest admissible mass at $t_j$
is $\beta_j+s_j\min\{t_j,\kappa_j\}$. Maximize the profit
$\sum_{j\ne i}s_jy_j$ under $0\le y_j\le\kappa_j$ and
$\sum_{j\ne i}y_j\le R$ by filling segments in nonincreasing slope
order. Exchanging occupied lower-slope resource for available
higher-slope resource never decreases the objective, proving optimality.
Remaining resource can be allocated to unused physical capacities,
including coordinate $i$, since $R\le\sum_jr_j$. This cannot reduce
the objective or exceed the profit optimum: the resulting capped
allocation is itself feasible for that profit problem. Adding the
baselines gives $M_{-i}$ and preserves the original equality constraint.
\end{proof}

For $i\notin J$, zero remains a sound bound; a positive bound requires
a new membership proof. With moving support, the proposition does
not assert sharpness. For example, at $\rho=7/10$ the box
$[4,6]\times\{1\}\times\{3/4\}^2$ has $A=\{1,2\}$ and $J=\{1\}$.
Token 2 is retained at the lower endpoint and excluded at the upper
endpoint; assigning it $1/(1+6)$ would be incorrect.

Directed dyadic bounds on nonnegative slopes and capacities enclose
the greedy optimum by monotonicity; each bound must be sorted
independently. For a positive integer grid size $K$ and
$M_{-i}\in[M_i^-,M_i^+]$, agreement of
\[
 \left\lfloor K\frac{\ell_i}{\ell_i+M_i^+}\right\rfloor
 \quad\hbox{and}\quad
 \left\lfloor K\frac{\ell_i}{\ell_i+M_i^-}\right\rfloor
\]
certifies the exact grid floor of $\gamma_i$. A finite precision budget
may remain unresolved. The resulting family is an outer approximation
to the realizable head, and acquisition and conversion work must be
charged separately from the oracle.

\subsection{Correlated Polytopes with Few Unresolved Ranks at the Boundary}
\label{sec:boundary-polytope}

For a possible boundary token, only its own rank comparisons determine its
predecessor set. The order among those predecessors does not enter either
coverage or normalization. This observation gives a second tractable regime
for a family with more than one parameter, even if its total order changes.

Let $Q=\{x:Ax\le a\}$ be a nonempty bounded polytope given by rational
rows, and fix rational $0<\rho\le1$. The $m$ positive active
masses $w_j$ and the nonnegative external mass $E$ are rational affine
functions on $Q$. Require $\sum_jw_j\ge\rho Z$ everywhere, where
$Z=E+\sum_jw_j$. For each candidate boundary $b$, certify a set $F_b$ of
tokens always preceding $b$ and a set always following it, in the stable
order. These two disjoint sets and $U_b$ partition all competitors other than $b$. Write $d_b=|U_b|$. A conservative
choice of these sets suffices. Exact classifications use the extrema of
each pairwise affine difference over $Q$, breaking equalities by original
ID.

\begin{theorem}[Enumeration local to the boundary rank]
\label{thm:rank-local}
All continuous-law probability infima and suprema on $Q$ are computable
with $O\bigl(m^2+(1+m)\sum_b 2^{d_b}\bigr)$ rational linear
programs, each of size polynomial in the input length. This is polynomial
in the input length for fixed $\max_b d_b$, with arbitrary parameter
dimension. It also detects universality and possibility of membership.
\end{theorem}
\begin{proof}
For each $V\subseteq U_b$ set $H=F_b\cup V$, $I=H\cup\{b\}$ and
$S_A=\sum_{i\in A}w_i$. Intersect $Q$ with the comparisons that put
every member of $V$ before $b$ and every member of $U_b\setminus V$
after $b$. A comparison permitting an ID tie is weak, and the other
comparison is strict. Add
\[
                      S_H<\rho Z\le S_I .
\]
The resulting cell consists precisely of parameters whose stable
shortest covering prefix ends at $b$ with support $I$. Positivity gives
the shortest-prefix assertion. Every parameter belongs to exactly one
actual cell, including at ties and cutoff equality.

Admit a cell only when all its strict rows have a simultaneous strict
witness. One LP maximizes a common slack bounded above by one on the
strict rows, retaining the weak constraints. A positive optimum is
necessary and sufficient. In an admitted cell, convex interpolation
with its witness approximates every point of the weak closure. On that
closure the continuous extension of a retained coordinate is $w_i/S_I$.
Use that extension even when the actual support at a boundary point
changes. Compactness and positivity bound $S_I$ away from zero.
Each coordinate extremum is a linear-fractional program, hence one
LP after setting $t=1/S_I$, $y=tx$ and imposing the scaled
denominator equal to one \citep{charnes1962fractional}. For $S_I=c+d^\top x$ this gives
$Ay\le at$, $ct+d^\top y=1$ and $t\ge0$, together with the scaled
cell inequalities. At $t=0$ boundedness of $Q$ forces $y=0$,
contradicting normalization.
Unretained coordinates contribute zero. Take the extrema over admitted
cells and intersect or unite their supports for universal or possible
membership. This needs at most two optimization LPs per retained
coordinate per admitted cell, besides the pair classifications and
feasibility checks. Rational LP input sizes, including the sums and the
scale transformation, are polynomial in the original encoding.
\end{proof}

At $\rho=1/2$ consider $(4+x+y,2+x,2+y)$ on $[0,1]^2$. The last
two tokens exchange order, yet the first always covers exactly one half
of the total and has sharp floor one. Its independent coordinate hull
also admits $(4,3,3)$, giving floor at most $4/7$. For a separate
boundary check, the one-parameter example in
Figure~\ref{fig:nucleus-boundaries}(b) retains its unattained $1/2$
infimum when extended constantly in a second parameter. An exact
two-dimensional implementation agreed with a separate full-order,
vertex-intersection oracle on both extrema of every coordinate in
53 rational fixtures. An independent exact check of stable predecessor
masses verified all 344 coordinate endpoints in these and five additional
fixtures. Three endpoints were one-sided limits unattained on the family,
including the $1/2$ infimum above.

The strict-cell oracle in Appendix~\ref{sec:strict-cell-oracle} fixes
the whole permutation. Theorem~\ref{thm:rank-local} enumerates only
the subsets unresolved against each candidate boundary. It gives no
uniform small-$d_b$ guarantee. It applies to the declared mass
polytope; on a certified outer approximation it gives safe bounds
for the true family, with possible loss of sharpness. It does not
identify the polytope of reachable rounded model outputs. The bounds
can feed the continuous common-submeasure construction under its
stated assumptions. The finite-ticket implementation needs its separate
grid contract. The tests measured no acquisition or generation speedup.

\section{Certified Sampling and Numerical Targets}
\label{sec:sampling-core}

For a nonempty compatible family of laws, a vector $\alpha\ge0$ is a common
submeasure exactly when $\alpha_i\le c_i:=\inf_wP_w(i)$ for every
coordinate. Hence $\chi=\sum_ic_i$ is the largest possible mass of
completion-independent early outputs. Indeed, their probabilities
$\alpha_i$ must satisfy $\alpha_i\le P_w(i)$ at every compatible
completion; conversely, a common submeasure can be completed by the
nonnegative residual law. This familiar principle~\citep{devroye1986}
also bounds randomized early decisions whose joint law is independent
of the unknown completion. New information changes the compatible
family and may increase the ceiling. Coordinate minima need not share
a minimizer or sum to one; normalizing $c$ would generally destroy
the required domination.

\subsection{What a Fixed Exponential Field Can Certify}
\label{sec:fixed-noise-separation}

A common exponential or Gumbel field gives a useful comparison to
probability certificates~\citep{lorberbom2021generalized}. Consider the
full independent box with no external mass. Draw independent
$E_i\sim\operatorname{Exp}(1)$ once, independently of the box, and
reuse this field for every completion:
$R_w=\arg\min_{i\in N_\rho(w)}E_i/w_i$, with a fixed score-tie rule.
Let $J$ and $A$ denote the universal and possible sets.

\begin{theorem}[Robust agreement for a fixed exponential field]
\label{thm:fixed-noise-race-ceiling}
The probability that token $i$ wins simultaneously at every completion is
\[
 g_i=
 \begin{cases}
 \displaystyle\frac{\ell_i}{\ell_i+\sum_{j\in A\setminus\{i\}}u_j},
       &i\in J,\\[1ex]
 0,&i\notin J .
 \end{cases}
\]
Thus the robust agreement probability is $G=\sum_i g_i$. The sharp
common mass satisfies
\begin{equation}
 g_i\le c_i\le g_i/\rho,\qquad
 G\le\chi\le\min\{1,G/\rho\},\qquad
 0\le\chi-G\le(1-\rho)\chi\le1-\rho.
 \label{eq:fixed-noise-race-ceiling}
\end{equation}
These statements concern this fixed coupling and information family.
\end{theorem}
\begin{proof}
A nonuniversal token cannot win everywhere. For $i\in J$ and
$j\in A\setminus\{i\}$, a completion retains both with
$w_i=\ell_i,w_j=u_j$. To see this, start where $j$ is retained and
lower $w_i$. While $i$ precedes $j$, the strict predecessor gap
$H_j-\rho Z$ decreases by $(1-\rho)$ times the removed mass, so $j$
remains retained. If $j$ precedes $i$, universal retention of $i$
forces retention of $j$. Raising $w_j$ to $u_j$ cannot increase its
predecessor mass and cannot decrease the total, so $j$ remains retained.
Token $i$ remains retained throughout.

Outside the null set of finitely many endpoint-score ties, simultaneous
winning is therefore equivalent to
$E_i/\ell_i<E_j/u_j$ for every $j\in A\setminus\{i\}$.
The inequalities are sufficient pointwise; if one fails, the paired
endpoint completion just constructed prevents $i$ from winning.
Integration over $E_i=x$ gives
\[
 \int_0^\infty e^{-x}
       \prod_{j\in A\setminus\{i\}}e^{-u_jx/\ell_i}\,dx=g_i.
\]
The robust-winner events are disjoint. Also every retained denominator
is at most $w_i+\sum_{j\in A\setminus\{i\}}u_j$, giving $c_i\ge g_i$.
At the completion with $w_i=\ell_i$ and all other weights upper,
universal retention and $C\ge\rho Z$ give $c_i\le g_i/\rho$.
Summation and $\chi\le1$ prove the remaining bounds.
\end{proof}

The difference can be strict: for $\rho=1/2$ and
$(w_1,w_2,w_3)\in\{2\}\times[1,2]^2$ with token 1 first on ties,
$J=\{1\}$ and $A=\{1,2,3\}$. Then $G=1/3$ while $\chi=c_1=1/2$,
attained when the second retained weight is 2. This result specifies
the all-completion limit of one coupling; it does not bound arbitrary
couplings or algorithms that acquire more information.

\begin{corollary}[Sharp dimension-independent separation]
\label{cor:fixed-field-sharp-gap}
For every fixed rational $0<\rho<1$, there is a sequence of positive
rational independent boxes with increasing vocabulary size such that
$\chi-G\to1-\rho$ and $G/\chi\to\rho$. Thus the factor $1/\rho$ and
the additive bound $1-\rho$ in \eqref{eq:fixed-noise-race-ceiling} are
best possible uniformly in dimension.
This is a supremum over growing vocabularies, not a finite-dimensional
attainment claim.
\end{corollary}
\begin{proof}
Put $a=(1-\rho)/\rho$. For an integer $N\ge2$ large enough that
$u=a/N+a/(2N^2)<1$, fix one anchor mass at 1 and let each of $N$ tails
vary independently in $[\ell,u]$, where $\ell=a/(2N)$.
The anchor is always first. If the total tail mass $S\le a$, it alone
covers the threshold. Otherwise the largest tail exceeds $a/N$, while
$\rho(1+S)\le1+\rho a/(2N)<1+a/N$; exactly one tail is then retained.
The all-lower completion excludes every tail. Each tail is possible:
set it to $u$ and all others to $u-a/[4N(N-1)]\ge\ell$. It is uniquely
largest among the tails, and $S=a+a/(4N)>a$. The universal set is
therefore the anchor alone, and every coordinate is possible.
The largest normalizer is $1+u$, attained at the all-upper completion.
Consequently
\[
 \chi=\frac{1}{1+u},\qquad
 G=\frac{1}{1+Nu}=\frac{\rho}{1+(1-\rho)/(2N)}.
\]
Taking $N\to\infty$ proves both limits.
\end{proof}

\subsection{Exact Deferred Sampling with a Held Ticket}
\label{sec:ext-held-bin}
\label{sec:lazy-reservation}

Let the completed target be rational, $P_i=a_i/C$, with integer
$a_i\ge0$ and $C=\sum_i a_i>0$. Fix $K=2^b$ with integer $b\ge0$.
Before drawing a ticket,
an inexpensive certificate supplies integers $q_i\ge0$ with
$q_i/K\le P_i$ at every compatible completion, and nonnegative
integer reservation widths $U_i$ with
\[
 Q=\sum_iq_i\le K,\qquad G_{\rm slot}=\sum_iU_i\le K-Q.
\]
In ascending original-ID order, slot $i$ starts at
$s_i=\sum_{j<i}U_j$ in the residual ticket range. A later sound floor
$c_i\le P_i$ supplies $d_i=\max\{0,\lfloor Kc_i\rfloor-q_i\}$.
Only the bound for a visited slot need be evaluated.

The fallback is defined before this evaluation in terms of the actual
target and the fixed layout. Put
\begin{equation}
 R_i=Ka_i-Cq_i,\qquad e_i=\min\{CU_i,R_i\},\qquad h_i=R_i-e_i.
 \label{eq:ext-residual-integers}
\end{equation}
On the $(K-Q)C$ elementary residual tickets, permanently assign the
first $e_i$ positions of $[Cs_i,C(s_i+U_i))$ to token $i$.
The other positions, including the unreserved tail, are holes. Compress
them in their original order and map their indices by the cumulative
integer masses $(h_i)$ in a fixed token order. Call the resulting
complete deterministic map $F_P$.

\begin{theorem}[Held-ticket reservation sampling]
\label{thm:ext-lazy-sampling}
\label{thm:reservation-sampling}
Draw $u$ uniformly from $\{0,\ldots,K-1\}$, independently of the
pre-ticket certificates and layout. If $u<Q$, return from
the cumulative counts $(q_i)$. Otherwise retain $r=u-Q$.
Within slot $i$, return $i$ early if $r-s_i<d_i$. On any other
branch, obtain the exact target, independently draw
$v\in\{0,\ldots,C-1\}$ uniformly, and return $F_P(rC+v)$.
The output law is exactly $P$. For fixed increments, testing every
positive-width slot invokes a certificate with probability
$G_{\rm slot}/K$ and adds early-return probability
$\sum_i\min\{U_i,d_i\}/K$.
\end{theorem}
\begin{proof}
The holes have cardinality
$H=(K-Q)C-\sum_i e_i=\sum_i h_i$. Order-preserving compression is a
bijection, so $F_P$ assigns exactly $e_i+h_i=R_i$ elementary tickets
to $i$. Its unconditional probability, including the cheap branch,
is $q_i/K+R_i/(KC)=a_i/C$. For an accepted offset $t=r-s_i$,
$t<U_i$ and $t<d_i$. Soundness gives $d_iC\le R_i$, whence
\[
 tC+v<\min\{CU_i,R_i\}=e_i\qquad(0\le v<C).
\]
Thus every early return agrees pointwise with the completed map.
The slot counts prove the stated probabilities. Zero widths,
$H=0$ and $Q=K$ require no undefined lookup.
\end{proof}

This pointwise proof also permits finite adaptive acquisition after a
ticket. A transcript may depend on the visited slot or offset, provided
its certified family contains the actual completion and its accepted
floor is sound. The original cheap counts, slots and $F_P$ stay fixed.
Conditioning on a ticket-selected transcript does not create a new
uniform ticket, so the fixed-increment counting formula cannot be
reused without accounting for that dependence. A skipped or failed
certificate proceeds on the held residual ticket; it cannot restart
an unconditional draw. An acquired aggregate can increase the accepted
prefix of an existing slot under this same proof. An upper bound on
possible gain for the old box need not remain valid for the smaller
acquired family.

The $b$-bit grid limits only early certified mass. If every sharp floor
$c_i$ for the same information family is used and all its increments
fit their reservations, the early-return mass is
$\sum_i\lfloor Kc_i\rfloor/K$. Its loss from the sharp common mass is
$0\le\chi-\sum_i\lfloor Kc_i\rfloor/K<|J|/K$ for $J\ne\varnothing$,
and zero otherwise. With $K=2^{80}$ and $|J|\le10^6$, it is below
$8.3\times10^{-19}$. Exact integer rejection from fresh unbiased bits
supplies the residual uniform integer with variable bit consumption.
The final distribution remains rational-target exact; it is not
restricted to an 80-bit probability grid.

For fixed increments, nonnegative certificate costs $\kappa_i$ and
a common nonnegative dense cost $D$, the
idealized additional cost relative to the same-layout no-query sampler is
\begin{equation}
 \sum_i\frac{U_i}{K}\kappa_i
 -\frac{\sum_i\min\{U_i,d_i\}}{K}D.
 \label{eq:ext-lazy-cost}
\end{equation}
Preparation, random draws, fallback differences and cleanup must also
be charged. One visited slot needs one coordinate, so selected scalar
refinement and an efficient cheap sampler with no reservations are
necessary controls. The construction composes established submeasure
and deferred-evaluation ideas~\citep{devroye1986,bringmann2017sampling};
the sharp-floor computation supplies the problem-specific information.

\paragraph{Exact selected decisions with early rejection.}
For a held local offset $z$ in an unchanged token reservation, put
$h=q_i+z+1$. Acceptance is equivalent to
\[
 \lfloor K\ell_i/M_i\rfloor\ge h
 \quad\Longleftrightarrow\quad hM_i\le K\ell_i.
\]
Every admitted candidate $V$ in Section~\ref{sec:selected-query} is at
most $M_i$, so $hV>K\ell_i$ proves rejection immediately. Equality
does not reject; acceptance requires the completed maximum. The strict
test remains valid for a candidate represented only by a one-sided
supremum. Cheap bins, reservations, witness gate and the completed
residual map remain unchanged, giving pointwise agreement with the
original selected predicate. This optimization does not permit
ticket-dependent omission of a full progressive certificate vector.

\paragraph{Matched inexpensive controls.}
Write $\underline c_i$ for the original inexpensive floor, using the
available possible-mass, coverage and boundary caps of
Proposition~\ref{prop:ext-cheap-caps}, and
$q_i=\lfloor K\underline c_i\rfloor$. The efficient control $C_0$
returns from these bins with zero reservation widths. These caps can
improve on the plain fixed-field bound $g_i$.
For a selected universally retained token, recompute a cheap cap
$\widehat M_i$ on the own-lower slice with the appropriate upper
external mass. The selected cheap control $C_r$ uses
\[
 \widetilde c_i=\max\{\underline c_i,\ell_i/\widehat M_i\},
 \qquad d_i^{\rm ref}=\lfloor K\widetilde c_i\rfloor-q_i.
\]
Own-coordinate monotonicity and the cap give
$0\le d_i^{\rm ref}\le d_i$ for the sharp increment. The original
cheap bins, slots and fallback map remain fixed, and recomputed
membership and cap work are charged. In full-vector opportunity
tables, $C_0$ and $C_r$ denote the respective summed grid probabilities.
Selected scalar sharp and joint sharp policies are denoted $X_s$
and $X_b$ when that distinction is needed. Common targets and initial
tickets do not imply that the no-reservation control shares the
refinement arms' residual map.

\subsection{Progressive Acquisition under a Fixed Target}
\label{sec:progressive-precision}
\label{sec:progressive-sampler-contract}

A separate staged construction uses full certificate vectors rather
than fixed token reservations. Let $b^{(1)},\ldots,b^{(L)}$ be a finite
prospective sequence of integer vectors satisfying
$0\le b_i^{(t)}\le\lfloor KP_i\rfloor$, with omitted sparse entries
zero. The entire sequence and stage schedule must be jointly
independent of the initial uniform ticket, conditional on the input.
Computation may be deferred until a stage is reached.
Set $q_i^{(0)}=0$ and
$q_i^{(t)}=\max\{q_i^{(t-1)},b_i^{(t)}\}$.
Starting with $r=u$, stage $t$ lays out the increments
$q_i^{(t)}-q_i^{(t-1)}$ in ascending ID order at the beginning of
the remaining range. It either returns there or subtracts their total
and continues.

\begin{theorem}[Progressive retained-ticket composition]
\label{thm:progressive-retained-ticket}
After the final stage, let $q_i=q_i^{(L)}$ and $Q=\sum_iq_i$.
On failure draw an independent uniform $v\in\{0,\ldots,C-1\}$ and
map $rC+v$ through the cumulative nonnegative integer masses
$Ka_i-Cq_i$. This procedure has exact output law $P$.
\end{theorem}
\begin{proof}
Condition on the prospective certificate sequence. Inductively, exactly
$q_i^{(t)}$ original tickets have returned $i$, and the remaining
tickets are mapped bijectively and in order onto
$\{0,\ldots,K-\sum_iq_i^{(t)}-1\}$. The stage operation preserves this
invariant. Pairing the final range with $v$ is a bijection onto its
elementary residual lattice. Therefore token $i$ receives total
probability $q_i/K+(Ka_i-Cq_i)/(KC)=a_i/C$. If $Q=K$ the
fallback is unreachable. Averaging over an independent certificate
sequence preserves the law.
\end{proof}

This proof does not authorize ticket-dependent rearrangement of full
stage vectors; such acquisition requires the fixed-map argument above.
For example, let $K=2$ and $P=(1/2,1/2)$, and select the single-stage
vector $(1,0)$ when $u=0$ but $(0,1)$ when $u=1$. Each vector is
sound, yet both tickets return token 1: the first directly and the
second through its residual. Sound coordinates alone therefore do
not justify this dependence.
Progressive numerical screens can produce coarse boxes, refine them
with a BF16 screen and finally evaluate the exact head. Independently
constructed boxes are intersected coordinatewise; certificate counts
are accumulated by maxima. A stronger cheap refinement or the joint
sharp solver can follow the coarse screen, with matched common
engineering in every arm. Appendix~\ref{sec:numeric-details} gives
the coarse and fine enclosure contracts.

\subsection{Exact Acquisition and Support Certificates}
\label{sec:active-acquisition}

Let $\mathcal F$ be any nonempty family of positive full-vocabulary masses,
and let $A$ contain every compatible nucleus. Suppose all members have the
same acquired masses $a_i>0$ on $A$. Sort them by decreasing mass with the
original-ID tie rule as $\pi_1,\ldots,\pi_m$, and put
$C_r=\sum_{s\le r}a_{\pi_s}$, $C_0=0$ and $S=C_m$.
For a completion $w$, write $E(w)=\sum_{j\notin A}w_j$ and define
\[
 \mathcal L=\left\{\min\{r:C_r\ge\rho(S+E(w))\}:w\in\mathcal F\right\},
 \qquad k_*=\min\mathcal L,\quad k^*=\max\mathcal L.
\]

\begin{proposition}[Acquired-active prefix certificate]
\label{prop:active-acquisition}
The universal and possible sets are exactly the first $k_*$ and $k^*$
acquired IDs. For $s(r)=\min\{k\in\mathcal L:k\ge r\}$, when defined,
all sharp bounds are
\[
 c_{\pi_r}^{A}=\frac{a_{\pi_r}}{C_{k^*}}\ind\{r\le k_*\},\qquad
 \sup_{w\in\mathcal F}P_w(\pi_r)=
 \begin{cases}a_{\pi_r}/C_{s(r)},&s(r)\text{ exists},\\0,&\text{otherwise}.
 \end{cases}
\]
Outside $A$ both bounds vanish. Every extremum is attained, the common
mass is $C_{k_*}/C_{k^*}$, and the law is identified if and only if
$k_*=k^*$. The statement allows correlated, finite and nonclosed families;
it does not supply an oracle for their attainable lengths.
\end{proposition}
\begin{proof}
Deleting omitted IDs from a full nucleus leaves a prefix of the unchanged
acquired order. Containment guarantees a covering prefix, whose length
depends only on $E(w)$. Thus the law image is the finite set
$P^{(k)}_{\pi_r}=a_{\pi_r}\ind\{r\le k\}/C_k$, $k\in\mathcal L$.
The lower bound uses exclusion at $k_*$ or the largest retained normalizer
at $k^*$; the upper bound uses the smallest attainable normalizer including
position $r$. Each length has a compatible completion, so the extrema are
attained without compactness. The first token's probability changes strictly
with length, proving the identification equivalence.
\end{proof}

For the original independent mass box with $A$ certified before acquisition,
outside sums fill $[E_-,E_+]$, where
$E_-=\sum_{j\notin A}\ell_j$ and $E_+=\sum_{j\notin A}u_j$.
Writing $k_\pm=\min\{r:C_r\ge\rho(S+E_\pm)\}$ gives
$\mathcal L=\{k_-,\ldots,k_+\}$ and $s(r)=\max\{r,k_-\}$ for $r\le k_+$.
Given these exact totals, all bounds retain the
$O(m\log(m+1))$ arithmetic/comparison and $O(m)$ storage bounds, with
polynomial intermediate bit lengths for rational inputs. General-family feasibility is additional
work: length $k$ is attainable precisely when some compatible total lies in
$(C_{k-1}/\rho-S,C_k/\rho-S]$.

The shared-normalizer control using the exact universal prefix and largest
attainable normalizer equals $c^A$ coordinatewise. For conservative totals,
the displayed outer lower vector is sharp for the actual family if and only
if compatible completions attain both endpoint \emph{crossing lengths};
the endpoint totals themselves need not be attainable. This follows because
the lower vector's positive support identifies its minimum length and its
first probability identifies its largest normalizer. This remains an
elementary acquisition specialization, not a sharp-only advantage.

\paragraph{A restricted rounded-head family.}
For a fixed binary32 head, let $h(t)=(t,h_2,\ldots,h_d)$ range over a finite
set of stored vectors. If acquired rows have zero first coefficient and
omitted rows have nonnegative first coefficient, admitted P24E masses on $A$
are fixed and omitted masses are monotone in $t$. With certified containment,
the two endpoint head evaluations therefore give exact lower bounds and
identification for this actual rounded family; their acquisition cost is
charged. Reachability from a trained backbone remains an additional constraint.
Missing lengths still affect upper bounds. At temperature 1, dimension 64
and $\rho=9/10$, take
30 acquired rows $e_2$, three omitted rows $e_1$, and
$h\in\{(-3,0,1,0,\ldots),(0,0,1,0,\ldots)\}$, with acquired IDs first.
Acquired masses are 1 and outside masses are either $\mathrm{RN}_{24}(e^{-3})$
or 1. Then $\mathcal L=\{28,30\}$: position 29 has upper probability $1/30$,
not the unattainable continuous-interval value $1/29$.

For the rational target, $q_i^A=\lfloor Kc_i^A\rfloor$ are sound
counts for the existing retained-ticket completion. This statement
does not identify them with the sharp counts of a finite inverse-CDF
implementation. A stage acquiring the original possible set is fixed
by the input and preliminary certificate, independently of the initial
ticket, even when its computation is deferred until that stage is
reached. It may therefore update counts by coordinatewise maxima in
the progressive construction. If $k_-=k_+$, the resulting known
target completes the held residual without acquiring outside rows.
Failure of an earlier stage does not authorize a fresh unconditional
target draw. Original counts, residual positions and random-state
consumption remain governed by the declared completed sampler.

Forming the omitted totals directly from the original $V$ endpoints
adds $O(V)$ work. The original possible-set computation, selected-row gathering, exact
dot rounding, target-mass conversion, sorting, count construction,
fallback, failure paths and amortized preparation must all be charged.
Finite qualification of the prefix calculation does not certify the
floating or exact arithmetic used to acquire the supplied masses.

For a deterministic backbone and cache update satisfying numerical
admission at each reached history, applying
Theorem~\ref{thm:progressive-retained-ticket} conditionally with a
ticket-independent stage schedule and fresh ideal bits preserves the
corresponding P24E autoregressive joint law by induction. Finite seeded
trajectory checks qualify the tested executions; they do not establish
an ideal-bit distribution or improvement in generated-text quality.

\paragraph{Acquisition cost.}
Fix the input and a ticket-independent certificate sequence and schedule. Let $Q_0,Q_1$ be
the cumulative counts before and after a reached refinement and put
$r_j=1-Q_j/K$. If an added setup costs $d\ge0$ on every call, the reached stage has
finite conditional mean cost $\kappa\ge0$, and the old and new residual
completions have finite conditional mean costs $D_0,D_1\ge0$, the expected cost change is
\[
 \Delta T=d+r_0\kappa+r_1D_1-r_0D_0
          \ge d+r_0\kappa-r_0D_0.
\]
A zero-probability branch contributes zero; other changed preparation
and cleanup must be included. The stage is reached on $K-Q_0$ tickets and
leaves $K-Q_1$ tickets. Consequently certified bounds
$d\ge d^-$, $\kappa\ge\kappa^-$ and $D_0\le D_0^+$ give a rejection rule:
\begin{equation}
 d^-+r_0\kappa^-\ge r_0D_0^+
 \quad\Longrightarrow\quad \Delta T\ge0.
 \label{eq:acquisition-cost-rejection}
\end{equation}
Such a stage cannot improve expected current-step cost even if it removes
all remaining completion work. Timing estimates alone do not certify this
rule; evaluating the guard must also be charged. With $D_0=D_1=D$,
$\Delta T=d+r_0\kappa-(Q_1-Q_0)D/K$ and
$0\le(Q_1-Q_0)/K\le r_0$. Across inputs, average $r_0(x)D(x)$ rather than
multiply separate means. Equal merged counts add no early bins, but
identification can still reduce $D_1$. Removing a stage preserves the
completed map and RNG state only if it consumes no sampler randomness
and changes no subsequent computation or target identification.
Zero observed fallbacks do not imply $r_0=0$.

For the original one-set acquisition/fine schedule, let $Q_f$ be the final fine-stage
count, or $Q_1$ when no fine stage is used. With $r_f=1-Q_f/K$ and
$I=\ind\{k_-=k_+\}$, the expected exact row work remains
$|A|r_0+V(1-I)r_f$; this is not a latency prediction. Selected-row and dense
kernels differ, and all screens, conversion, construction, randomness and
amortized preparation are charged.

\paragraph{Acquisition before support certification.}
Computing the entire possible set is not necessary before acquiring exact
rows. Let $A$ be an input-determined set of acquired original identifiers,
with positive exact masses $a_i$. Suppose the omitted masses have total
$E\in[E_-,E_+]$ and individual upper bound $\tau$; replace
$E_+$ by $\min\{E_+,(V-|A|)\tau\}$. If tokens are omitted, let
$j_0=\min\{j:j\notin A\}$. Sort acquired tokens by decreasing mass,
with increasing original identifier breaking ties, and put
$C_r=\sum_{s\le r}a_{\pi_s}$ and $S=C_{|A|}$.

\begin{proposition}[Support certification after acquisition]
\label{prop:acquire-first-support}
Suppose
\[
 k_\pm=\min\{r:C_r\ge\rho(S+E_\pm)\}
\]
exist. If no token is omitted, or if
\[
 a_{\pi_{k_+}}>\tau
 \quad\text{or}\quad
 (a_{\pi_{k_+}}=\tau\ \text{and}\ \pi_{k_+}<j_0),
\]
every compatible nucleus lies in $A$. Sound lower probabilities are
$a_{\pi_r}/C_{k_+}$ for $r\le k_-$ and zero otherwise; their sum is
$C_{k_-}/C_{k_+}$. If $k_-=k_+$, the complete nucleus law is identified
without acquiring the omitted masses.
\end{proposition}
\begin{proof}
Every omitted token has priority at most the pair $(\tau,j_0)$ under
the stable ordering. The first $k_+$ acquired tokens precede that pair,
and their mass covers $\rho(S+E_+)$, hence the threshold at every
compatible total. The full ordering therefore reaches coverage before
any omitted token enters. Its retained set is exactly the first
$k(E)=\min\{r:C_r\ge\rho(S+E)\}$ acquired tokens.
Monotonicity gives $k_-\le k(E)\le k_+$ and the stated probability
bounds. Equal endpoint lengths determine the full retained mass vector.
\end{proof}

The endpoint interval may be conservative. Thus identification is
sufficient when the lengths agree; their disagreement does not prove
nonidentification for the physically attainable rounded head. The
matched prefix-based shared-normalizer control gives the same displayed
lower vector. This elementary certificate is acquisition
engineering, not a new sharp-only advantage.

\paragraph{Omitted totals without individual mass conversion.}
Let $F$ denote the monotone, declared dot-to-P24E mass map, including its
rounding operations. For dyadic width $\delta$, replace each omitted
lower dot endpoint by $\delta\lfloor\underline z_j/\delta\rfloor$
and each upper endpoint by
$\delta(\lfloor\overline z_j/\delta\rfloor+1)$.
Certified endpoint conversions, multiplied by their exact bucket counts,
give $E_-,E_+$. A converted maximum omitted upper endpoint gives $\tau$.
At a closed admitted domain edge, a bucket endpoint may be replaced by
that edge only while it remains an outward bound. The tie test uses
the minimum of \emph{all} omitted identifiers: a lower logit can have
the same rounded mass as the largest omitted logit.
This reduces conversion queries to occupied bucket endpoints and declared
caps. It still charges the full dot screen, selection, histogram scan,
exact aggregate arithmetic, acquired rows and failed expansions. The
implemented dense histogram also charges the bucket-index span; its
allocation is not bounded solely by the number of occupied buckets.

\paragraph{Weighted support preparation with unchanged policy controls.}
For positive mass intervals $[\ell_i,u_i]$ and $\rho=p/q\in(0,1)$,
put $R_i=(q-p)\ell_i+pu_i$ and $U=\sum_i u_i$.
Use decreasing mass and increasing original identifier as the stable priority.
Order the lower endpoints by this priority. Let $B$ be the shortest
prefix whose cumulative $R$ weight reaches $pU$, let $b$ be its last
coordinate, and let $A$ contain every upper priority at least the
lower priority of $b$.

\begin{proposition}[Weighted support reduction]
\label{prop:weighted-support-reduction}
Every compatible nucleus lies in $A$, and every universal token lies in $B$.
For $i\in B$, define
$\mathcal U_i=\{j\ne i:(u_j,j)\text{ precedes }(\ell_i,i)\}$.
Then $\mathcal U_i\subseteq A$, and the exact original universal set is
\[
 J=\left\{i\in B:
   \sum_{j\in\mathcal U_i}\big((q-p)u_j+p\ell_j\big)
       <p\sum_{j=1}^{V}\ell_j\right\}.
\]
Writing $E_-=\sum_{j\notin A}\ell_j$ and $E_+=\sum_{j\notin A}u_j$,
membership at $E_+$ on $A$ gives the exact possible set $C$.
The existing constant-excluded-total $C_0$, $C_r$ and sharp calculations apply
on $C$ with the original $J$ and excluded total $\sum_{j\notin C}u_j$.
\end{proposition}
\begin{proof}
Write $L_B=\sum_{i\in B}\ell_i$ and
$U_{B^c}=\sum_{j\notin B}u_j$. The selected prefix satisfies
$L_B\ge\rho(L_B+U_{B^c})$.
Its mass fraction therefore covers the target at every completion, and
every member of $B$ precedes every omitted upper priority. Coverage is
reached before a token outside $A$ enters. For $i\notin B$, set the
coordinates of $B$ and coordinate $i$ to their lower endpoints and the
remaining coordinates to their upper endpoints. All of $B$ precedes $i$
and already reaches coverage, so $i$ is not universal.
For $i\in B$, all possible predecessors of its lower priority lie in $A$;
the displayed strict inequality is exactly the full-family worst-preceding-mass
test. Equality excludes $i$ because coverage has already been reached.
For fixed inside masses, increasing the unranked excluded total only
extends the retained prefix. Thus universal membership uses the lower
total, whereas possible membership and worst retained probabilities of
original universal tokens use the upper total. Both endpoint totals are
attainable independently of the inside vector. Removing additional OUT
coordinates at their upper masses preserves this possible set and the
original sharp problem.
\end{proof}

Only $A$ is sorted for the exact membership calculations. The implementation
also removes its remaining universally OUT coordinates before computing the
shared boundary cap: retaining a larger sound superset can weaken $C_0$ even
though it preserves validity. This step preserves the original strong
$C_0$/$C_r$/sharp controls; the gain sought is preparation cost, not a weaker
baseline or a new sharp-only probability improvement. The aggregate never
participates as a ranked pseudo-token. Conservative external totals would
instead define an outer family, to which any sharpness claim must be limited.

The qualified median-of-medians implementation takes $O(V)$ comparisons
and exact arithmetic operations before the $O(|A|\log(|A|+1))$ membership work.
The measured default uses \texttt{std::nth\_element}, for which the selection
claim is average-linear, not worst-case-linear. Exact-integer bit costs depend
on the exponent span. All full-vector endpoint conversion, scans, allocation,
failed stages and completion remain charged; this reduction neither avoids
the full screen nor asserts a sublinear vocabulary-access cost.

Candidate ladders and refinements are determined by the input, including
previously acquired masses, independently of the held ticket. Failed
support tests add no counts. Certified counts are merged by maxima and
an identified target completes the held residual, so the progressive
sampling theorem applies. In a batched autoregressive execution this
statement conditions on the actual \emph{whole-batch} history, cache and
schedule. It does not identify BF16 batch-four arithmetic with isolated
batch-one execution or with a different native finite sampler.

\subsection{Sharp Bounds for a Specified Finite-Grid Law}
\label{sec:finite-grid-affine}

A finite numerical sampler requires certificates for its own output law.
Fix a positive integer $K$. Select the affine family's exact stable nucleus, draw a uniform integer
$U\in\{0,\ldots,K-1\}$, and return the first retained token whose cumulative
mass $B$ satisfies $UC<KB$, where $C$ is the retained total. For previous
and inclusive prefix masses $A_i,B_i$, token $i$ has exactly
\begin{equation}
 N_i(t)=\left\lceil K B_i(t)/C(t)\right\rceil
        -\left\lceil K A_i(t)/C(t)\right\rceil
 \label{eq:finite-grid-preimages}
\end{equation}
ticket preimages. This exact integer-comparison inverse CDF is a third
declared target; it is neither the ideal categorical law nor the native
exponential race.

\begin{proposition}[Phase-aware finite-grid certificate]
\label{prop:finite-grid-affine}
Given the affine family's complete constant-order/support partition with
$L$ point and open-cell records, the required affine prefix coefficients,
and $J$ universally retained tokens, the
$J$ potentially nonzero sharp counts $q_i=\min_tN_i(t)$ require $O(JL)$
additional exact rational and integer-quotient operations. Other counts
are zero; explicitly writing a dense vector adds $O(m)$ work.
The bound is independent of $K$ as an
operation count; intermediate bit lengths are polynomial in the input
encoding and $\log K$. In the common-order case, the complete cost is
$O(m\log(m+1)+mJ)$ operations and $O(m)$ stored numbers. For the same
family's continuous sharp probability $c_i^{\rm aff}$,
\[
 \lfloor Kc_i^{\rm aff}\rfloor\le q_i
 \le\lfloor Kc_i^{\rm aff}\rfloor+1.
\]
\end{proposition}

The proof in Appendix~\ref{sec:finite-grid-proof} minimizes each count
without enumerating its grid crossings. Those crossings cannot simply be
discarded: at $K=8$ and $\rho=1$, the fixed-order family
$(3+t,3/2,3/2-t/2,3/2-t/2,1/2)$ has constant total 8. Token 2 has constant
categorical probability $3/16$, yet its count is 2 at both endpoints and
1 at $t=1/4$.

Allocate $q_i$ initial tickets in a fixed order. On failure, map the held
residual ticket through the actual counts $N_i-q_i$. Every token then
has exactly $N_i$ preimages; at $K=2^b$, precisely $b$ unbiased bits
suffice without a residual draw. This familiar completion principle
preserves the specified finite-grid law, rather than the reference CDF
map's pointwise outputs. The additional result is the sharp count
calculation; its gain over the rounded continuous certificate is at most
$J/K$, which may be negligible.

\subsection{P24E and Native Operations Have Different Contracts}
\label{sec:numeric-contract-core}
\label{sec:certification-main}

For stored finite binary32 weights $W$ and hidden vector $h$, the
declared P24E target is
\begin{equation}
 D_i=\sum_jW_{ij}h_j,\qquad
 z_i=\operatorname{RN}_{32}\!\left(\operatorname{RN}_{32}(D_i)/T\right),
 \qquad w_i=\operatorname{RN}_{24}(\exp z_i).
 \label{eq:p24e-target}
\end{equation}
The dot and exponential are exact real values; every rounding is
nearest, ties to even. RN24 has 24 significant binary bits in a
binary64 carrier, including its exponent range. It is not binary32.
The primary target uses exact $T=1$, exact rational $\rho=9/10$,
zero logit shift and ascending original IDs. The declared sensitivity
grid has $T\in\{1/2,1,2\}$ and
$\rho\in\{4/5,9/10,19/20\}$. Post-temperature logits in
$[-690,690]$ give positive normal carrier masses.
Appendix~\ref{sec:numeric-details} supplies the dense reference,
BF16 reduction proof, conversion and entry conditions.

The earlier native compatibility pipeline widens BF16 logits to binary64 and uses
binary64 softmax, stable sorting and cumulative sums, with threshold
\texttt{0x1.ccccccccccccdp-1}, the binary64 representation of
\texttt{0.9}. Its one-sample CPU multinomial uses a finite
exponential-race operation. Neither the threshold nor the final draw
is the P24E contract. Appendix~\ref{sec:native-statewise} proves a
separate statewise compatibility result when supplied native weights,
order, operations and generator consumption match. Because both
samplers receive the complete retained weights, that result does not
avoid head acquisition. The separate batched generation study executes
a named FP32 Torch pipeline and does not infer its law from this earlier
binary64 compatibility result.

Exactness under ideal random bits also differs from deterministic
finite-seed execution. For a positive integer $N$, a uniformly selected
seed from $N$ possibilities can realize only probabilities $n_i/N$
with integer $n_i$. It can
represent $P_i=a_i/C$ exactly only if $C$ divides $Na_i$ for every
$i$. This restriction applies to seeded versions of the proposed
sampler as well. It does not apply to the variable-bit ideal residual
construction. Finally, bounds comparing generated sequences require
the actual history-conditional kernels, including the posterior
generator-state law; fresh-seed fixed-input tests do not identify
that law. Appendix~\ref{sec:conditional-sequence} states the transfer
argument.

\section{Evaluation}
\label{sec:evaluation}

We distinguish certificate computation, gains from correlation information,
and complete generation cost. Certified-head studies use P24E at exact
$\rho=9/10$ unless specified otherwise. Native references retain their
separately declared laws. For a common screen, $C_0$ uses cheap bins,
$C_r$ refines the selected coordinate with a cheap normalizer, and
$X_s,X_b$ use scalar/joint sharp bounds. Refinement arms share reservations
and residual completion; $C_0$ need not share their finite map.
Articles, not checkpoints, tickets, tokens or repeated blocks, are source
units. Appendix~\ref{sec:empirical-protocol} specifies protocols and
verification scope; the companion preserves complete tables, raw records,
failures and claim-level provenance. Unavailable historical outcomes are
marked as inherited reports, separately from saved-record reconstruction
and fresh execution.

\subsection{Exact Certificates and Selected Queries}
\label{sec:all-floor-utility}

Scalar and joint C++17/GMP implementations share endpoint conversion,
membership, compression, cheap caps, shortcuts and rational serialization.
Four paired timing rounds balance arm order and charge invocation,
allocation, decoding and cleanup, excluding model/head acquisition and
loading. Development crosses sixteen articles, two checkpoints, two
prompt types and 10-/12-bit screens. Frozen continuation replication
uses sixteen validation and 32 confirmation articles disjoint from known
project exposure, acquiring 96 prompt-end states and 192 boxes. All
rational vectors and $2^{80}$ counts agree exactly.

\begin{table}[tbp]
\centering
\begin{tabular}{@{}lrrrrrr@{}}
\toprule
Split & Articles & Boxes & Scalar & Joint & Ratio & Faster\\
\midrule
Development & 16 & 128 & 84.813 & 2.917 & 29.071 & 114/128\\
Validation & 16 & 64 & 181.716 & 3.817 & 47.602 & 62/64\\
Confirmation & 32 & 128 & 279.304 & 4.020 & 69.485 & 120/128\\
\bottomrule
\end{tabular}
\caption{Complete certificate-call milliseconds; ratios divide unrounded
means. Faster counts boxes with lower joint paired-round means, retaining
all adverse boxes. Development uses a different prompt design.}
\label{tab:all-floor-utility}
\label{tab:heldout-certificate}
\end{table}

Confirmation's median/geometric-mean per-box ratios are 23.861/15.569,
with range 0.771--514.582. Article-deletion ratios of means are
59.274--71.008 (development: 25.362--30.154), sensitivity ranges rather
than confidence intervals. Heavy tails and cohort differences preclude
interpreting the pooled ratio as a typical-token or generation speedup.

The strengthened scalar selected-query control reuses endpoint orders,
repairs the conditioned upper order linearly and shares strict rejection.
The 128-box, eight-policy, four-round schedule has one ordinary and two
conditional positions per box: 12,288 measured calls. Preparation,
solving and decoding are charged; acquisition, RNG and fallback are not.

\begin{table}[tbp]
\centering
\begin{tabular}{@{}lrr@{}}
\toprule
Policy & Ordinary & Conditional\\
\midrule
$C_0$ & 2.783 & 2.753\\
$C_r$ & 2.739 & 2.932\\
Strengthened scalar decision & 2.744 & 4.415\\
Selected-scan decision & 2.790 & 2.959\\
\bottomrule
\end{tabular}
\caption{Policy-prefix milliseconds for four of eight policies; these
exclude complete-sampler costs.}
\label{tab:selected-scan}
\end{table}

The scalar/selected ratio is 1.492 conditionally but 0.984 ordinarily.
Only one of 128 distinct ordinary tickets reaches sharp optimization,
with one extra return. The 256 forced conditional positions contain 239
distinct box--ticket pairs, 207 distinct sharp additional returns and
24 $C_r$ returns. Seventeen repeated positions remain in the scheduled
means and add no returns. Conditional success does not estimate natural
branch frequency.

\subsection{Correlation Beyond Same-Information Controls}
\label{sec:affine-evaluation}

Sixteen shared articles and two checkpoints define 32 full-vocabulary
families $p(t)=(1-t)p^0+tp^1$. Endpoint exponentials at temperatures
0.8 and 1.2 are stored binary64 values, interpreted as exact dyadics and
normalized. The family consists of these mixtures, not every temperature
or realizable rounded head. Endpoint orders agree, but every family
changes support. The strongest comparator is the coordinatewise maximum
of the minimal box-hull bound, universal-prefix shared-normalizer bound
and prefix-overshoot bound. The latter controls were added retrospectively
and use full event information; no cheap-acquisition claim is made.

\begin{table}[tbp]
\centering
\begin{tabular}{@{}lrrrrr@{}}
\toprule
Checkpoint & Box & Strong control & Affine & Added mass & Strict gain\\
\midrule
Base & 0.411512 & 0.548948 & 0.551856 & 0.002908 & 16/16\\
Instruct & 0.678038 & 0.732307 & 0.747918 & 0.015611 & 10/16\\
\bottomrule
\end{tabular}
\caption{Mean common mass over sixteen families per checkpoint. Added
mass and strict gains compare against the strongest control.}
\label{tab:affine-evaluation}
\end{table}

All 32 families improve over the box (pooled gain 0.105112); only 26
improve over the stronger control, with mean residual gain 0.009260,
six exact ties and article-deletion range 0.008483--0.009817. Exact
comparisons cover 1,572,864 coordinates and 58 additional memberships.
Endpoint minima are unsound in sixteen families. These are common-mass
gains, not sampling-speed or quality gains; all 32 rows and exact
comparisons remain in the companion.

The phase-aware grid oracle uses the same families at 16, 32 and 53 bits.
At 53 bits every family gains a ticket over $\lfloor2^{53}c_i\rfloor$,
but mean added mass is only $59/2^{58}\simeq2.047\times10^{-16}$.
Maximum support 3,048 gives
$\operatorname{TV}\le1,524/2^{53}<1.692\times10^{-13}$ from the declared
categorical mixture. This is an inverse-CDF result, not native/P24E
identity or practical acceleration.

\subsection{Strong Controls and Prior Negative Evidence}
\label{sec:progressive-evaluation}
\label{sec:fused-preparation}
\label{sec:active-evaluation}
\label{sec:lazy-development}
\label{sec:empirical-implications}
\label{sec:batched-evaluation}

Earlier studies explain why faster certificates did not produce competitive
generation. The 768-call complete-head schedule retains 264 of 288 planned
state--precision cells and all 24 EOS absences. None of 57 reached matched
sharp stages returns, and all eighteen quantized checkpoint--arm combinations
lose to BF16 $C_0$ at every charged horizon. Fused preparation improves
constructor costs 1.765--2.209-fold, but BF16 still wins all 36 confirmation
cost comparisons; none of 93 reached sharp stages returns. A subsequent
8,448-call campaign returns on 520 of 562 reached quantized calls, yet its
attainable shared-normalizer control has identical counts and no configuration
beats both BF16 controls. All 768 BF16 calls return initially, with mean
mass 0.999722/0.999712/0.999632 across Base/Instruct/Qwen. There is little
ordinary completion work left to avoid.

The prior full-generation study has 1,920 request executions and 10,502
tokens across fifteen checkpoint/arm cells. Its Instruct primary
$C_0$/candidate cost ratio is 0.988843, with source-group deletion range
0.985934--0.998098; no checkpoint beats every same-target control.
These are amortized raw-text costs including sampler setup, warmups and
close, with decoding/scoring outside the timer; individual latency was
not recorded. All 8,366 P24E timing calls avoid dense completion.
A cheap-first replay on exposed histories yields a prepared-head ratio
of 1.0078, block range 0.91336--1.10403 and unchanged-code A/A ratio
1.0174. Residual masses are only 0.019947\%/0.010947\%/0.007701\%.
These results establish neither robust competitive acceleration nor a
sharp-only benefit.

The prior strict-quality panel has 1,152 independently re-decoded sequences
from 128 articles. Candidate/dense/native correct counts are respectively
0/0/0 for Base, 31/22/33 for Instruct and 82/78/81 for Qwen; constant yes
scores 81. Candidate invalid counts are 127/81/3, all reaching the
fixed eight-token limit and remaining incorrect. All twelve Holm-adjusted
$p$ values are one \citep{holm1979simple}, establishing neither superiority
nor noninferiority.
Complete prior tables, cost boundaries, source sensitivities, failures
and adverse cells are preserved in the companion. Recovered earlier
BoolQ/head records also fail their competitive criterion. Missing SQuAD,
fidelity and native-stream outcomes are excluded from the current
numerical basis, with their exact gaps in
Appendix~\ref{sec:historical-evidence}; new experiments do not authenticate
those unavailable historical observations.

\subsection{Exact-Law Shared Head Acquisition}
\label{sec:shared-generation}

The preceding studies identify two different costs: computing a sharp
certificate once intervals exist, and acquiring those intervals during
generation. Almost-saturated BF16 $C_0$ leaves little dense completion
to avoid, while separate requests reread the same output-head weights.
We therefore change acquisition rather than adding another rare
refinement. Up to four active requests share each packed-weight load;
each lane retains the original BF16 accumulator instructions, operand
order, final reduction and outward bounds. Five to eight active lanes
use two consecutive chunks. Arithmetic remains $O(BVd)$; the improvement
is weight reuse, not a new asymptotic or sharp-mass principle.

Identical intervals give identical $C_0$ counts. With the same per-request
bit stream, the held-ticket decisions, residual completion and RNG
consumption are identical. Induction through the deterministic backbone,
KV cache and stopping rule therefore preserves complete token histories
and every deterministic quality score. This statement requires the
declared numerical environment and does not equate native Torch with
P24E. The new MPFR fallback also checks positivity, shape and both rounded
enclosing endpoints before accepting a value, repairing the missing
implementation check described in Appendix~\ref{sec:numerical-admission}.

The controls receive comparable engineering. A batched dense P24E head
uses binary64 GEMM centers with the existing outward $2du_{64}$ row-norm
error bound; ambiguous RN32 coordinates use compiled exact integer dots
with an overflow-checked \texttt{int128} path and GMP fallback. An
interpreted Fraction loop is not used as the timed dense competitor.
The separate native reference applies a BF16 head only to active rows,
then stable FP32 sort, softmax, cumulative coverage and CPU multinomial.
It has a different finite law. Across the three recovered checkpoints,
development qualification checks 12,011,520 dense RN32 coordinates,
36,034,560 screen coordinates, 288 paired calls and three deliberately
forced residual completions; these are not held-out performance samples.

\paragraph{Prospective complete generation.}
After implementation and analysis freeze, an outcome-blind sample selects
32 WikiText-2 test articles from 57 eligible known-identity-disjoint
articles, using 128-word prefixes and at most 32 generated tokens
\citep{merity2017pointer}. A separate 256-article BoolQ panel supplies its
first 32 articles for an eight-token timing workload. All arms run fresh
backbone calls and caches on one CPU thread at batch four. Arm order is
counterbalanced within each source batch; the primary Instruct/WikiText
cell has five blocks and an unchanged scalar A/A repeat, and the other
five cells have three blocks. The eight batches per cell, not the blocks
or tokens, are source clusters. Complete cost includes model preparation,
sampler construction, warmup, text input, actual generation, decoding and
cleanup at the declared lifetime. Appendix~\ref{sec:shared-protocol}
specifies the common-load charge, readiness timestamps and exclusions.

\begin{table}[tbp]
\centering\small\setlength{\tabcolsep}{3pt}
\begin{tabular}{llrrrrrrr}
\toprule
Model & Task & Scalar $C_0$ & Shared $C_0$ & Dense & Native & $R_0$ & $R_D$ & $R_N$\\
\midrule
Base & WikiText & 930.361 & 881.392 & 1333.298 & 903.196 & 1.056 & 1.513 & 1.025\\
Base & BoolQ & 461.519 & 443.462 & 560.735 & 457.961 & 1.041 & 1.264 & 1.033\\
Instruct$^*$ & WikiText & 1014.285 & 971.078 & 1428.185 & 977.952 & 1.044 & 1.471 & 1.007\\
Instruct & BoolQ & 498.700 & 492.655 & 587.463 & 496.455 & 1.012 & 1.192 & 1.008\\
Qwen & WikiText & 2711.561 & 2487.900 & 4544.563 & 2748.335 & 1.090 & 1.827 & 1.105\\
Qwen & BoolQ & 1205.596 & 1198.715 & 1365.526 & 1222.544 & 1.006 & 1.139 & 1.020\\
\bottomrule
\end{tabular}
\caption{Fresh complete generation: milliseconds per request at the declared finite lifetime, including the common preparation charge and arm-specific setup. Each cell uses 32 articles and batch four; $^*$ marks the five-block primary cell, versus three blocks elsewhere. $R_0,R_D,R_N$ are scalar, dense and native complete cost divided by shared-$C_0$ cost; a ratio above one favors shared acquisition. Native has a different finite law. These are amortized costs, not individual response latencies.}
\label{tab:shared-complete-generation}
\end{table}

Table~\ref{tab:shared-complete-generation} reports every planned cell. The primary complete-cost ratios are 1.044494 against scalar $C_0$ and 1.470720 against batched dense P24E. The original practical gate fails because the scalar ratio is below 1.05. Both comparisons favor shared acquisition in every primary block, and their descriptive bootstrap lower endpoints are 1.027000 and 1.420642. The scalar A/A online ratio is 1.015174, within the frozen two-percent tolerance. The failed gate is retained.

In the primary cell, the timed sampling-and-decoding component falls from 32.803 to 25.487 seconds, while backbone time is 123.132 versus 123.289 seconds. Thus a component improvement is diluted by unchanged backbone work and setup. Both $C_0$ arms and dense P24E generate 4,900 primary tokens; native generates 4,825. The mean observed decoded-text readiness is 3795.992 versus 3627.898 ms for scalar and shared $C_0$, distinct from the amortized costs.

The primary native ratio is 1.007079, with descriptive interval [0.983680, 1.034355]. The secondary Qwen/WikiText native ratio is 1.104680. Across the six cells, shared acquisition improves point costs over the dense control, but the Instruct and Qwen BoolQ scalar comparisons have adverse blocks and intervals crossing one. Appendix~\ref{sec:shared-timing-details} retains all descriptive intervals, actual token counts and readiness measurements. These results qualify a CPU acquisition improvement; they do not show a sharp-only or GPU serving advantage.

\paragraph{How much work remained after the cheap screen?}
All 12,604 recorded shared-$C_0$ steps across the six timing workloads
returned at the initial screen. To separate this observation from the
effect of the particular random draws, let $Q_s$ denote the initial
integer count on saved step $s$. With its input fixed and a uniform
80-bit ticket, exactly $(2^{80}-Q_s)/2^{80}$ of the grid reaches a
later stage. Averaging the recorded counts gives $0.015611\%$ over
all six workloads and $0.011648\%$ over the 4,900 primary steps.
Even a perfect post-screen refinement can save completion only on
that remaining fraction. The averages weight recorded visits, including
repeated timing blocks. They describe fixed inputs and give no estimate
for changed autoregressive histories or for a cheaper initial screen.

\paragraph{Singleton strict quality.}
Quality uses the full 256-article sample without replacement from a fixed
2,371-article eligible BoolQ frame, one fixed source-specific seed and a
single-request batch. This makes an article's potential output independent
of its sampled companions. The strict yes/no parser counts every malformed
answer as incorrect. For correctness and validity, separately, an exact
hypergeometric upper bound on paired harm gives a conservative lower bound
on the finite-frame candidate-minus-control difference. The frozen margin
is two percentage points, with Bonferroni families of six C0 comparisons
and twelve secondary dense/native comparisons, kept separate. The
randomization statement assumes uniform independent source-selection
bits. It concerns this finite frame and fixed seeds, not deployment or
future-seed quality; the C0 pathwise theorem has its own contract.
Singleton noninferiority does not certify native quality at batch four,
where batch shape can change BF16 backbone and head rounding.

\begin{table}[tbp]
\centering
\begin{tabular}{lrrrrrr}
\toprule
& \multicolumn{2}{c}{Shared/scalar $C_0$} & \multicolumn{2}{c}{Dense P24E} & \multicolumn{2}{c}{Native}\\
Model & Correct & Invalid & Correct & Invalid & Correct & Invalid\\
\midrule
Base & 0 & 256 & 2 & 253 & 1 & 255\\
Instruct & 72 & 142 & 52 & 152 & 68 & 153\\
Qwen & 176 & 2 & 177 & 5 & 170 & 5\\
\bottomrule
\end{tabular}
\caption{Fresh singleton strict quality: every count is out of 256 sampled articles. Shared and scalar $C_0$ have identical token paths and RNG post-states on every pair; their columns are combined only for that reason. Invalid answers count as incorrect. Constant yes scores 161/256 and constant no 95/256.
}
\label{tab:shared-quality}
\end{table}

All 768 singleton shared/scalar pairs agree in tokens and RNG post-states. The original finite-frame harm-only bound supports 6/6 primary noninferiority endpoints; each lower bound is -1.729 percentage points against the frozen $-2$-point margin. This statistical statement is separate from the conditional pathwise theorem.

The original secondary family supports 0/12 dense/native endpoints. The separately frozen paired-net analysis supports 0/12. Table~\ref{tab:shared-quality-bounds} reports every paired harm, benefit and lower bound from both methods; neither method is selected after observing the results. These counts concern the stated finite frame and fixed singleton seeds. Noninferiority against a weak control does not establish useful absolute accuracy, and the adverse outcomes in Table~\ref{tab:shared-quality} remain visible.

\section{Related Work}
\label{sec:related-work}
\paragraph{Optimization over a changing nucleus.}
Imprecise highest-density regions optimize robust covering sets for
normalized families \citep{coolen1992ihdr}, while softmax bounds keep all
coordinates in the denominator \citep{wei2023convex}. Here each numerical
completion selects its own whole-token nucleus before a named token's
sharp probability is minimized. Interval-order methods are established
\citep{woeginger2003interval,buchheim2022robustknapsack}. The selection
adversary of \citet[Section~4.2, Lemma~7 and Theorem~8]{henke2025selection}
has fixed cardinality and leader costs; its algorithm takes $O(n^2)$
time for a fixed leader solution. \citet[Sections~4.1--4.2,
Example~1 and Remark~2]{buchheim2022robustknapsack} already provide the
head/forced/optional decomposition, an interior optimum and one-point
intersection handling. Their knapsack model fixes sizes and leader
payoffs, lets the leader choose capacity before the adversary acts,
and permits a fractional boundary item.
Their interval-uncertainty algorithm takes $O(n^2\log n)$ time
\citep[Theorem~2]{buchheim2022robustknapsack}.
Here the same uncertain masses
determine ordering, coverage and normalization, requiring a separate
magnitude-dependent feasible-event and all-coordinate argument.
Figure~\ref{fig:nucleus-boundaries} rules out endpoint-only evaluation,
without claiming to exclude every possible reduction.

Linear-fractional optimization on a fixed cell, convex top-$k$ sums and
kinetic ordering are standard \citep{boyd2004convex,basch1999mobile}.
\citet[Remark~4]{buchheim2022robustknapsack} also obtain polynomial
tractability for uncertainty in the convex hull of a fixed number of
supplied coefficient vectors. Theorem~\ref{thm:rank-local} instead
fixes the number of unresolved comparisons at each candidate boundary
and allows arbitrary parameter dimension. Within each feasible cell the
normalization step is the classical linear-fractional transformation
\citep{charnes1962fractional}.
The contribution is a complete feasible-event reduction for the changing
nucleus and shared optimization across all tokens. Decoding games instead
optimize strategies against distributional adversaries
\citep{chen2025decoding}; optimization-based decoding derives truncation
rules from supplied scores and support constraints \citep{ji2026decoding}.
Preserving a given next-token law also preserves its local-normalization
distortion \citep{kempton2025local}.

\paragraph{Certification and calibration.}
Desmoothing relates a model law to an unknown true distribution
\citep{hewitt2022desmoothing}. Basis-aware truncation certifies support
under explicit family assumptions \citep{finlayson2024closing}, whereas
conformal generation calibrates sets against labels and statistical
assumptions \citep{ravfogel2023conformal,ulmer2024nonexchangeable}.
Our families describe numerical completions or declared mixtures; their
sharp bounds imply neither true-token support nor statistical calibration.

AdaptiveSoftmax provides probabilistic approximation guarantees and sketches
nucleus refinement \citep[Appendix~D.2]{baharav2024}. Certified
low-precision greedy heads also precede this work
\citep[Sections~2--3]{mausberg2026verifiedprogress}.
CSV-Decode combines geometric row pruning, top-$k$ certificates, softmax
approximations and a nucleus-coverage stopping rule \citep{liu2026csvdecode}.
Membership or coverage alone does not determine sharp renormalized
probabilities. We therefore compare against both inexpensive membership
and normalizer controls and stronger controls using the same acquired
or affine-family information. Exact acquired-prefix lower bounds equal
their attainable shared-normalizer control.

\paragraph{Coupling and exact execution.}
The shared-Gumbel agreement formula and its nonmaximality are known
\citep{lorberbom2021generalized}; related work treats communication-free
coupling \citep{daliri2025coupling} and nested prefixes of one unchanged
probability vector \citep{khanbayov2026nested}. Our fixed-field theorem
additionally shows that the required extreme ratios are attainable while
both tokens remain retained. Corollary~\ref{cor:fixed-field-sharp-gap}
constructs positive rational boxes approaching the maximal gap $1-\rho$.
This comparison concerns one noise field and the stated information family.

Common-submeasure completion, rejection sampling, random-bit generation and
refinable probability searches are standard
\citep{devroye1986,saad2025random,maddison2014astar,mussmann2016mips,
       mussmann2017fast,bringmann2017sampling}.
We supply sharp nucleus probabilities to these principles and distinguish
ideal-bit, finite-seed and native-operation contracts. For the specified
integer inverse CDF, the affine oracle also resolves interior count phases
without enumerating tickets; continuous sharp probabilities can miss them.
Exactness alone gives no execution-cost advantage.

For a different neural interface, \citet[Theorem~7.1]{mausberg2026exactsampling}
gives an exact softmax decoder whose conditional expected work is polynomial
in log context length under their bounded-parameter neural interface,
fixed affine key rank and positive RMSNorm stabilizers, including key
creation and precision refinement. Those structural
hypotheses and rank-dependent costs do not provide sharp nucleus floors
or a practical guarantee for the rounded heads evaluated here.

GPU systems provide sorting-free sampling \citep{xing2025sortingfree},
fused head evaluation and categorical sampling, including top-$k$-then-top-$p$
for $k\leq28$ on one GPU \citep[Appendix~N]{ruiz2026flashsampling}, and
pivot-based top-$k$/top-$p$ selection \citep{park2026qrita}.
Our CPU certificates provide no speed comparison with these systems.
A serving comparison would need matched numerical targets, batch shapes
and complete generation costs.

\section{Discussion and Limitations}
\label{sec:discussion}

The joint algorithm computes a full sharp vector at the asymptotic arithmetic cost
of one scalar normalizer sweep. This is a certificate-computation result;
general common-submeasure sampling is an established principle.
Correlation-aware optimization measures information discarded by a
coordinate hull and improvement beyond a control using the same family.
The finite-grid oracle resolves additional CDF phases, although the extra
mass observed at 53 bits is too small to support a practical speed claim.

\paragraph{Information and realizability.}
With fixed acquired masses and certified containment, attainable prefix
lengths determine exact bounds and law identification. Two compatible
crossing witnesses can certify sharpness of an outer lower vector;
missing lengths can still alter upper bounds. The monotone rounded-head
extension covers a restricted family and charges endpoint acquisition.
The new rounded-affine construction shows why constant exact-logit order
alone does not provide a precision-independent support-event bound. It
is a boundary for explicit enumeration, not general computational hardness
or trained-backbone reachability.

We also tested a shared projection/residual-ball family, using rounding
preimage slabs instead of treating RN32 observations as exact real dots.
The frozen 48-case actual-head development diagnostic failed: its per-cell
median interval widths after one anchor were approximately
$2.27\times10^5$--$9.40\times10^5$ times the BF16 screen widths.
Its containing-family derivation and full adverse records are supplied;
the floating QR and clamping calculations are diagnostic, not qualified
production bounds. No production acceptance or latency was measured for
this rejected design.
Theorem~\ref{thm:rank-local} gives exact extrema on explicitly supplied correlated
mass polytopes with few unresolved rank comparisons per boundary. Its
construction cost and practical rank widths on real heads remain unmeasured.
Useful low-cost certificates for general correlated or reachable rounded
heads therefore remain unresolved. Acquired-prefix lower bounds also
equal their attainable shared-normalizer control, so acquisition alone
does not establish a sharp-only advantage.

\paragraph{Computation and complete generation.}
The cost identity accounts for setup, refinement and residual completion.
Near-saturation of a cheap certificate leaves little completion work to
avoid; \eqref{eq:acquisition-cost-rejection} gives a sufficient condition
for skipping an unprofitable refinement under justified cost bounds.
Timing estimates cannot make this a universal hardware guarantee.
The earlier complete-cost and saved-history studies retain their adverse
results; conditional replay savings were too rare and unstable to support
a competitive acceleration claim.

Shared acquisition addresses the ordinary weight-load cost instead.
The fresh primary study reduces the sampling-and-decoding component while
leaving about 123 seconds of backbone work unchanged, producing a complete
scalar/shared ratio of 1.044494. The 1.05 practical gate fails despite
favorable primary blocks and an admissible A/A ratio. The dense P24E
comparison is substantially more favorable. Native results are mixed in
strength across workloads, with a 1.104680 secondary Qwen/WikiText ratio
but a primary interval crossing one. The source clusters, different native
law, actual stopping lengths and complete cost boundary are essential to
those interpretations. These gains belong to shared $C_0$ acquisition,
not additional sharp acceptance.

\paragraph{Quality and statistical scope.}
Identical $C_0$ intervals, held-ticket decisions and random-bit consumption,
combined with the same deterministic backbone/cache and stopping rules,
preserve complete finite token paths by induction. More generally, equal
conditional ideal laws at every whole-batch history preserve sequence-law
and bounded-score distributions. That statement does not equate distinct
finite-seed maps or native numerical laws.
All 768 singleton $C_0$ pairs match. The original six-endpoint finite-frame
analysis supports the two-point noninferiority margin against scalar $C_0$;
neither secondary method supports any of its twelve dense/native endpoints.
This is insufficient evidence of noninferiority, not proof of inferiority.
Absolute correct counts are 0/72/176 of 256 across Base/Instruct/Qwen,
compared with 161 for constant yes. In particular, equivalence preserves
weak Base/Instruct task quality under this strict protocol.
The singleton article/seed design gives fixed finite-frame potential
outcomes. Its exact randomization bounds do not certify new seeds, tasks,
other batch shapes or deployment populations. Batch-four native quality would require its own comparison.
Known-identity exclusion does not certify absence from pretraining.
Eight timing source batches remain eight clusters after repeated blocks;
the bootstrap summaries are descriptive, and deletion ranges are
sensitivities. GPU serving, larger checkpoints, concurrency, cross-host
performance and broad open-ended quality are outside the executed scope.

\section{Conclusion}
Sharp nucleus probabilities admit a joint near-linear lower-bound
algorithm, a complementary NP-complete decision boundary, and exact
oracles for specified correlated and finite-grid families. Rounding can
invalidate a naive transfer of affine-mass event complexity to hidden-state
families. Fresh complete-generation experiments establish conditional CPU
acquisition savings and preserve the failed primary practical gate.
A competitive sharp-only method still requires a tight, inexpensive
information family with enough residual work to repay its acquisition.

\section*{Reproducibility}
The companion contains the frozen protocols, raw trajectories, adverse
runs, exact oracles and instructions for recovering the pinned model
tensors and dependency wheels. Appendix~\ref{sec:historical-evidence}
identifies historical records whose original bytes remain unavailable.
The two fixed-input analyses in this paper use the released arrays and
integer counts. A new host or compiler needs separate numerical
qualification before timings can be compared.

\paragraph{Use of AI tools.}
OpenAI Codex assisted with manuscript editing, proof review, executable
checks of the archived data and preparation of the reproducibility package.

\appendix
\section{Exact Exclusion and Elementary Denominator Bounds}
\label{sec:ext-compression-sampling}
\label{sec:ext-saturation}

Let $\mathcal A$ be a certified superset of every original nucleus,
$\mathcal O$ its complement, and
\[
 E_- =\sum_{j\in\mathcal O}\ell_j,\qquad
 E_+ =\sum_{j\in\mathcal O}u_j,\qquad
 \mathcal B_{\mathcal A}=\prod_{j\in\mathcal A}[\ell_j,u_j].
\]
Write $N_E(v)$ for the active prefix reaching
$\rho(E+\sum_{j\in\mathcal A}v_j)$, retaining original IDs.
External mass is unranked and contributes only to coverage.

\begin{theorem}[Exact external saturation]
\label{thm:ext-saturation}
The original normalizer supremum and original membership sets satisfy
\begin{align}
 \sup_{w\in\mathcal B}C(w)
 &=\sup_{v\in\mathcal B_{\mathcal A}}C_{E_+}(v),
 \label{eq:ext-supremum}\\
 J&=\bigcap_{v\in\mathcal B_{\mathcal A}}N_{E_-}(v),\qquad
 Q=\bigcup_{v\in\mathcal B_{\mathcal A}}N_{E_+}(v).
 \label{eq:ext-two-slice-membership}
\end{align}
Here $Q$ is the original possible set; $\mathcal A$ may strictly contain it.
For every originally universal token $i\in J$, the same $\mathcal A$
and $E_+$ give its conditioned normalizer $M_i$, with only its active
interval replaced by $[\ell_i,\ell_i]$.
\end{theorem}
\begin{proof}
Removing positions outside $\mathcal A$ leaves the original nucleus
unchanged. For fixed active weights, its sorted order and positive
prefix sums are fixed; increasing the outside total only increases
the crossing index and retained mass. Both outside endpoint assignments
are feasible independently of the active coordinates. Thus the largest
mass uses $E_+$, universal membership uses $E_-$, and possible membership
uses $E_+$. Fixing an originally universal coordinate preserves every
outside exclusion and changes no outside endpoint, proving the last claim.
\end{proof}

The admission condition \eqref{eq:ext-admission} holds automatically
for this reduction: the full active prefix must cover at every
completion. An upper slice is a certificate domain, not a substitute
target distribution. If further compression removes a token from that
slice, add its upper endpoint to $E_+$; any later change to an excluded
upper endpoint requires updating the external sum.

\begin{proposition}[Elementary upper-slice caps]
\label{prop:ext-cheap-caps}
Consider any admissible upper-slice box, including an own-coordinate
restriction. Let $J_+,Q_+$ be its universal and possible sets, and let
$\beta$ bound its boundary weight at every completion. For $\rho<1$,
each expression below bounds its retained normalizer:
\begin{equation}
 \sum_{j\in Q_+}u_j,\qquad
 \rho\left(E+\sum_{j\in\mathcal A}u_j\right)+\beta,\qquad
 \frac{\rho\left(E+\sum_{j\in\mathcal A\setminus J_+}u_j\right)+\beta}
      {1-\rho}.
 \label{eq:ext-cheap-caps}
\end{equation}
One valid boundary bound is $\min_{j\in J_+}u_j$ when $J_+$ is nonempty.
Alternatively, order $Q_+$ by decreasing upper endpoint. For any prefix
$T$ satisfying
\begin{equation}
 \frac{\sum_{j\in T}u_j}
 {E+\sum_{j\in T}u_j+\sum_{j\in\mathcal A\setminus T}\ell_j}<\rho,
 \label{eq:ext-event-boundary}
\end{equation}
$\max_{j\in Q_+\setminus T}u_j$ is valid. The empty prefix gives a
fallback bound. The strict test cannot hold for $T=Q_+$, since $Q_+$
contains a covering nucleus at every completion; hence this maximum
is over a nonempty set. Minima of available boundary and denominator
bounds remain valid.
\end{proposition}
\begin{proof}
The nucleus lies in $Q_+$, proving the first cap. Its predecessor fails
coverage, so $C<\rho Z+t$ for boundary weight $t\le\beta$, proving
the second. Write $Z=C+O$. Every universal token is retained, hence
$O\le E+\sum_{\mathcal A\setminus J_+}u_j$, and
$(1-\rho)C<\rho O+\beta$ proves the third.
The boundary is no heavier than any universal retained token.
The left side of \eqref{eq:ext-event-boundary} maximizes the fraction
of total mass carried by $T$ over the box. If it is below $\rho$,
the nucleus includes a token outside $T$ and its boundary is no heavier
than that token, proving the event bound.
\end{proof}

Both elementary controls and sharp optimization must receive the same
compression and boundary anchors. Newly universal tokens on the upper
slice can strengthen its caps but need not be original output atoms.
For $\rho=3/4$ and intervals $[4,4],[1,1],[1/10,1/2]$, the third
token is always excluded. The second has probability $1/5$ at the
upper outside slice and zero at the lower slice, so its original floor
is zero. At $\rho=1$, admission forces $E=0$ and the relevant
upper-endpoint sum gives the normalizer directly.

\section{Attainment and the Opposite Decision Problems}
\label{sec:sharp-hardness}
\label{sec:sharp-attainment}

\begin{proposition}[Minimum attainment]
\label{prop:sharp-minimum-attainment}
On the positive independent closed box, $C$ is lower semicontinuous
and attains its minimum.
\end{proposition}
\begin{proof}
The sum $S_k(w)$ of the $k$ largest coordinates is continuous, being
the maximum of finitely many linear subset sums. For $w^{(r)}\to w$,
take a subsequence realizing the liminf of $C$ and then one with
constant crossing index $k$. Coverage survives in the limit:
$S_k(w)\ge\rho\sum_jw_j$. Thus
$C(w)\le S_k(w)=\lim_r C(w^{(r)})$. Lower semicontinuity on the
compact box proves attainment.
\end{proof}

\begin{proof}[Proof of Theorem~\ref{thm:sharp-hardness}]
The proposition proves attainment. For NP membership, $\min C\le c$
is equivalent to existence of a nonempty set $S$ and a completion
satisfying the closed rational linear system
\begin{equation}
 \ell_j\le w_j\le u_j,\qquad
 w_j\ge w_k\ (j\in S,k\notin S),\qquad
 \rho\sum_jw_j\le\sum_{j\in S}w_j\le c.
 \label{eq:sharp-np-certificate}
\end{equation}
A true nucleus supplies a witness. Conversely, $S$ has the scalar mass
of a sorted $|S|$-prefix even at ties; it covers, so the actual shortest
covering prefix has mass at most $c$. This equivalence does not relax
an exact crossing's strict predecessor condition. For fixed $S$, the
bounded feasible rational polytope has a vertex of polynomial encoding
length: clear row denominators and use the determinant formula on
independent tight constraints. Therefore $S$ and a polynomial-length
rational completion form an NP certificate. For a known universally
retained anchor $i$ of fixed mass $h$, its maximum is $h/\min C$.
For $\tau>0$, the decision $\max P_i\ge\tau$ is equivalent to
$\min C\le h/\tau$; nonpositive thresholds are immediate. Fixed mass
and universal retention are polynomially checkable.

For hardness at any fixed rational $0<\rho<1$, write
$r=\rho/(1-\rho)$. Start with positive equal-cardinality
\textsc{Partition}: $2k$ positive integers $a_j$ of total $2A$ admit
a $k$-subset of sum $A$ or do not. This problem is NP-hard by a direct
reduction from \textsc{Partition} \citep{karp1972reducibility}.
An ordinary even-total instance $b_1,\ldots,b_n$ of total $2B$ maps
to $b_1+1,\ldots,b_n+1$ and $n$ copies of $1$, with cardinality $n$
and target $B+n$. Filling a partition subset with unit entries proves
one direction; subtracting the $n$ unit contributions proves the other.
Odd-total instances map to the fixed no-instance $(1,3)$.

Define
\begin{equation}
 \begin{split}
 d&=1+\max_j a_j,\quad D=(1+1/(2r))d,\quad
 T=(4k+8)(D+r+1),\\
 H&=(r+2)kT,\quad m=\lceil6k/r\rceil,\quad
 C_*=H+k(T+1)+A.
 \end{split}
 \label{eq:sharp-hard-parameters}
\end{equation}
Create $2k$ uncertain intervals, one fixed anchor $H$, and $m$ fixed
followers of weight $f$, where
\begin{equation}
 \ell_j=T-1-a_j/(2r),\quad u_j=T+1+a_j,\qquad
 f=\frac{3kT/r+k(1+1/r)+3A/(2r)}m.
 \label{eq:sharp-hard-intervals}
\end{equation}
For each fixed $r$, there are $O(k)$ followers and every rational has
polynomial encoding length. The constant depends on $r$; no uniform
polynomial bound in the bit length of a varying $\rho$ is asserted.

All uncertain weights lie in $(T-D,T+D)$ and are positive.
The anchor satisfies $H>T+D$. Since $rm\ge6k$ and $A\le k(d-1)$,
\[
 0<f\le T/2+(r+1)/6+A/(4k)<T-D.
\]
The last inequality follows from the definition of $T$ and $d\le D$.
Thus the anchor is uniquely largest and every uncertain token precedes
every follower. At the all-lower uncertain completion,
\begin{equation}
 \rho Z_{\min}=(r+3)kT+\frac{k(1-r)}{r+1}+\frac{A}{2(r+1)}.
 \label{eq:sharp-hard-total}
\end{equation}
A prefix with the anchor and fewer than $k$ uncertain tokens has mass
at most $H+(k-1)(T+D)$. The coverage threshold exceeds this by more
than $T-(k-1)D-k>0$, so such a prefix cannot cover anywhere.
A prefix with at least $k+1$ uncertain tokens exceeds $C_*$ by at least
\[
 T-(k+1)D-k-A\ge T-(2k+1)D>1/2.
\]
Reaching a follower includes all $2k$ uncertain tokens. Consequently
$C\le C_*$ requires precisely the anchor and a $k$-subset $S$.

Put $\delta=\sum_{j\in S}a_j-A\in\mathbb Z$. Selected upper bounds
give $C\le C_*+\delta$; excluded lower bounds and followers give
\[
 O\ge k(T-1)-(A-\delta)/(2r)+mf
      =C_*/r+\delta/(2r).
\]
Coverage is $C\ge rO$, and hence
\begin{equation}
 C_*+\delta/2\le C\le C_*+\delta.
 \label{eq:sharp-hard-balance}
\end{equation}
Negative $\delta$ is impossible; positive $\delta$ implies
$C\ge C_*+1/2$. For $\delta=0$, set selected weights to their upper
endpoints and the others to lower endpoints. Selected weights exceed
$T$ and excluded uncertain weights are below $T$. The anchor-plus-$S$
prefix has mass $C_*$ and outside mass $C_*/r$, so it covers exactly;
positivity makes every proper prefix fail. Thus
\begin{equation}
 \min C\le C_*\quad\Longleftrightarrow\quad
 \exists S:\ |S|=k,\ \sum_{j\in S}a_j=A.
 \label{eq:sharp-hard-equivalence}
\end{equation}
No-instances have minimum at least $C_*+1/2$. The fixed anchor is
universally retained, and its maximum probability is $H/\min C$.
This transfers the reduction to its probability-threshold decision
and completes both NP-completeness proofs. The construction establishes
no strong or approximation hardness claim.
\end{proof}

\section{Tractable Extrema under a Certified Common Order}
\label{sec:sharp-ordered-regime}

Suppose every completion has the stable order $1,\ldots,n$.
Certification requires $\ell_j\ge u_{j+1}$ at adjacent positions,
with the earlier ID first whenever equality can occur. Sorting upper
endpoints with IDs and checking these adjacent inequalities costs
$O(n\log(n+1))$ operations. This assumption permits changing nucleus
support; it does not require a fixed crossing length.

\begin{proposition}[Fixed-order extrema with external mass]
\label{prop:ordered-external}
\label{prop:sharp-ordered-minimum}
\label{prop:sharp-ordered-all-upper}
For a nonempty positive rational independent box with certified common
stable order, fixed rational $E\ge0$, and admission
\eqref{eq:ext-admission}, put $L_k=\sum_{j\le k}\ell_j$,
$U_k=\sum_{j\le k}u_j$, $L=L_n$, and $L_0=U_0=0$.
For $\rho<1$, define
\[
 k_E=\min\{k:U_k\ge\eta(E+L-L_k)\},\qquad
 \eta=\rho/(1-\rho).
\]
The universal set is the first $k_E$ positions, and
\begin{equation}
 \min C_E=\min_{k\ge k_E}\max\{L_k,\eta(E+L-L_k)\}.
 \label{eq:ordered-external-min}
\end{equation}
Token $i$ is possible exactly when
\begin{equation}
 L_{i-1}<\eta(E+u_i+U_n-U_i).
 \label{eq:ordered-external-possible}
\end{equation}
If impossible its upper probability is zero; otherwise, writing
$\delta_i=u_i-\ell_i$,
\begin{equation}
 \max P_i=\frac{u_i}{\displaystyle
  \min_{k\ge\max(i,k_E)}\max\{L_k+\delta_i,\eta(E+L-L_k)\}}.
 \label{eq:ordered-external-upper}
\end{equation}
All extrema are attained. Given the order, the minimum uses $O(n)$
arithmetic operations; all upper probabilities use
$O(n\log(n+1))$ arithmetic/comparison operations and $O(n)$ stored
numbers, with polynomial intermediate bit lengths. At $\rho=1$,
$E=0$, $\min C=L$, and $\max P_i=u_i/(u_i+L-\ell_i)$.
\end{proposition}
\begin{proof}
A prefix of length $k$ can cover exactly when
$U_k\ge\eta(E+L-L_k)$, by taking its upper endpoints and its suffix's
lower endpoints. These feasible lengths form a suffix. Admission
includes $n$, so $k_E$ is the smallest possible crossing and precisely
its first $k_E$ positions are universal.

At a feasible length, a covering prefix has mass at least both $L_k$
and $\eta(E+L-L_k)$. With its suffix at lower endpoints, continuous
independent prefix intervals realize every sum in $[L_k,U_k]$, and
thus the larger bound. A nucleus is a covering prefix, while every
covering prefix dominates its completion's nucleus mass. Minimizing
over covering prefixes therefore proves
\eqref{eq:ordered-external-min} without relaxing a strict crossing.

Own-coordinate monotonicity permits $w_i=u_i$. The most favorable
membership completion then places preceding coordinates at lower
endpoints and following coordinates at upper endpoints, giving the
strict test \eqref{eq:ordered-external-possible}. Suppose it holds,
and denote the denominator in \eqref{eq:ordered-external-upper} by
$g_i$. Every retained completion crosses at $k\ge\max(i,k_E)$ and
has mass at least $L_k+\delta_i$ and $\eta(E+L-L_k)$, hence at least
$g_i$.

Choose a minimizing $k$. If $g_i=\eta(E+L-L_k)$, fix the suffix at
lower endpoints and realize prefix sum $g_i$ with $w_i=u_i$; it lies
in the available interval $[L_k+\delta_i,U_k]$. Coverage is exact,
so positivity makes every shorter prefix fail and retains $i$.
Otherwise $g_i=L_k+\delta_i>\eta(E+L-L_k)$. At the completion with
all other coordinates lower, this prefix covers with mass $g_i$.
If $i$ is retained, its nucleus mass is at most $g_i$ and the lower
bound forces equality. If excluded, hold its predecessors lower and
continuously raise the coordinates after $i$ toward upper endpoints.
The threshold starts at most at $L_{i-1}$ and ends strictly above it
by the possibility test. An intermediate threshold in
$(L_{i-1},L_{i-1}+u_i]$ is attainable; the nucleus then ends at $i$
with mass $L_{i-1}+u_i\le g_i$. The same lower bound again forces
equality. Every construction preserves the independent box and its
certified order.

In each denominator, the two branches respectively increase and
decrease with $k$. Binary search on its admissible suffix locates their
crossing; that index and its feasible predecessor suffice. Prefix sums
evaluate each possibility test and objective in constant time. This
gives the operation and storage bounds, and constant-depth rational
expressions give polynomial bit lengths.
\end{proof}

For example, $[8,10]\times[3,4]\times[1,2]$ at $\rho=7/10$ has
one stable order but changing nucleus support, and minimum normalizer
$28/3$ attained at an interior weight. Endpoint-only enumeration is
therefore insufficient even in this tractable regime.

The external supremum reduction does not optimize an arbitrary
nonsure token's upper probability. Take active weights $(3,2,1)$,
six outside intervals $[1/10,9/10]$, and $\rho=9/20$.
All outside tokens are excluded because even the largest threshold
is $513/100<6$, below the full active mass. Their total ranges over
$[3/5,27/5]$. The mass-two token has endpoint-slice probabilities
$0$ and $1/3$, but attains $2/5$ at the interior external total $1$.
Whenever retained it accompanies the mass-three token, so $2/5$ is
its upper probability. Upper saturation remains exact only for the
objectives stated in Theorem~\ref{thm:ext-saturation}.

\section{Exact Qualification on Strict Nucleus Cells}
\label{sec:strict-cell-oracle}

For small rational instances, an independent exhaustive oracle fixes
a stable order $\pi$ and crossing length $k$. Adjacent order rows are
strict when their identifiers descend; it also requires
\[
 \sum_{r<k}w_{\pi_r}<\rho\left(E+\sum_jw_j\right)
 \le\sum_{r\le k}w_{\pi_r}.
\]
First form the weak rational polytope by closing strict rows. Admit it
only if every originally strict row has positive slack at some vertex.
This condition is exact: the barycenter of all vertices then satisfies
every strict row; a row tight at every vertex is tight everywhere.
Constant inconsistent rows are rejected. For a strict witness
$x^\circ$, every weak point $x$ is approached from the original cell
by $(1-\varepsilon)x+\varepsilon x^\circ$. Thus only admitted weak
polytopes are actual cell closures.

Use the affine prefix continuation
$C_{\pi,k}(x)=\sum_{r\le k}x_{\pi_r}$ on each closure, rather than
the possibly discontinuous actual $C_E$ at its boundary. For a retained
token the objective is $x_i/C_{\pi,k}(x)$, with positive denominator.
If $x=\sum_v\lambda_vv$ is a convex combination of vertices, then
\[
 \frac{x_i}{C_{\pi,k}(x)}
 =\sum_v\frac{\lambda_v C_{\pi,k}(v)}{C_{\pi,k}(x)}
          \frac{v_i}{C_{\pi,k}(v)}.
\]
Its extrema therefore occur among vertex values. Excluded tokens have
objective zero. Density gives the original cell's infimum and supremum
but not attainment. Test the optimal face for a strict witness before
declaring an attained extremum: the retained-probability face for value
$a$ is $x_i-aC_{\pi,k}(x)=0$, while an excluded-token zero objective
uses the whole polytope. This oracle qualifies finite candidate-formula
instances; it does not test the augmented batch-tree implementation,
establish its asymptotic cost, or identify the actual rounded-head
feasible family. Those require their separate proofs and checks.

\section{Complete Proof of the Affine Joint Oracle}
\label{sec:affine-proof}

The assumptions and notation are those of Theorem~\ref{thm:affine-joint}.
All event comparisons below are rational; an infinitesimal perturbation
is represented symbolically, not by a small floating-point number.

\paragraph{Events and cardinality.}
Two nonidentical affine coordinates change numerical order only at their
unique nonparallel crossing. Parallel distinct coordinates never tie;
identical coordinates keep ascending-ID order. Enumerating, sorting and
grouping the interior crossings costs
$O(m^2\log(m+1))$ operations. Endpoint ties are handled separately.
On a fixed-order open interval with order $\pi$, define
\[
 F_r(t)=\sum_{j\le r}w_{\pi_j}(t)-\rho Z(t),\qquad F_0(t)=-\rho Z(t).
\]
Positivity makes these gaps strictly increasing with $r$. The current
cardinality $k$ is characterized completely by
$F_{k-1}<0\le F_k$. Its next change can therefore occur only at an
increasing zero of $F_{k-1}$ or a decreasing zero of $F_k$.
A flat-zero prefix covers throughout the cell. Globally,
equation~\eqref{eq:affine-cardinality} gives at most $2(m-1)$ unit
changes, including exact-event and one-sided values: each convex
gap has a strict negative interval and its indicator changes at most
twice. Weak coverage and strict predecessor failure remain distinct.
Because $F_{r+1}(t)-F_r(t)$ is a strictly positive weight, two distinct
prefix gaps cannot vanish at the same parameter. A coverage event
therefore moves the boundary by at most one position, even when rank
crossings occur simultaneously.

\paragraph{Simultaneous ties and the sweep.}
At a crossing parameter $t_*$, each changing tie block is ordered by
ascending IDs at the point, by descending slopes immediately to the
right, and by ascending slopes immediately to the left; identical
slopes retain ID order. The connected components of the graph of
crossing pairs identify precisely these blocks. Identical affine
coordinates in a changing block connect through a coordinate of a
different slope. A block of $q$ coordinates containing at least two
slopes has at least $q-1$ nonparallel crossing pairs. Its $q$ touched
coordinates can thus be charged to at most twice that many pairs.
The total touched size is $O(m^2)$, including large blocks of identical
coordinates crossed by one moving coordinate.

Maintain token order, inverse positions and a balanced prefix-sum tree
storing the two affine coefficients. Prefix queries and descent to the
first covering prefix take $O(\log(m+1))$ operations. At an event,
coverage uses $F_r(t_*)\ge0$; on the right it uses lexicographic
nonnegativity of $(F_r(t_*),F'_r(t_*))$, and on the left of
$(F_r(t_*),-F'_r(t_*))$. The pair $(0,0)$ covers. These tests
preserve strictly increasing prefix masses, and admission guarantees
a covering final prefix.

Between consecutive distinct rank events, process the earliest
adjacent-gap root strictly after the current parameter and before
the next rank event. Record its exact weak-covering prefix and the
one-sided prefixes, then continue from its right-side cardinality.
Each such iteration changes cardinality,
so their total number is $O(m)$. At a rank event, record the preceding
open-piece continuation, reorder touched blocks by ID and record the
exact nucleus, then reorder by right-side slopes and record its
one-sided support. Coincident coverage and rank events are processed
at the same parameter with distinct exact and one-sided values.
Only in-domain sides are kept at 0 and 1. Sorting and updating the
touched coordinates costs $O(m^2\log(m+1))$ in total; resorting the
whole vocabulary at each event is unnecessary. The sweep enumerates
every constant-support open piece and every exact event support.

\paragraph{Universal membership.}
Initialize $J$ with the exact support at 0 and remove a token whenever
an excluded support is encountered. At pure coverage events, examine
only positions crossed by the boundary, totaling $O(m)$.
At a rank event, a token outside the touched blocks keeps its position
and can change membership only if the cardinality boundary crosses it.
Examining touched coordinates and crossed boundary positions therefore
costs $O(m^2)$ overall, plus endpoint passes. An open-piece exclusion
holds at actual parameters in that nonempty piece; an exact-event
exclusion is direct. Because all pieces and points were processed,
the final intersection is precisely the universal set. This avoids
an $m$-token scan at each of $O(m^2)$ events.

\paragraph{All probabilities from one envelope.}
On a constant-support piece write its continued normalizer $A+Bt$.
For a retained token,
\[
 \frac{d}{dt}\frac{a_i+b_it}{A+Bt}
       =\frac{b_iA-a_iB}{(A+Bt)^2}.
\]
The denominator stays positive even at continued endpoints.
The ratio is monotone or constant, so its open-piece infimum is
the smaller continued endpoint value. Include both continuations
and every actual event normalizer. There are $M=O(m^2)$ records.
A nonuniversal token has floor zero attained at an excluded parameter;
for a universal token the minimum over these records is its exact
infimum, whether attained or not.

Associate the line $L_{t,C}(\lambda)=1/C+(t/C)\lambda$ with each
record. Sort by decreasing slope, keeping the smaller intercept at a
duplicate slope. Store successive lines with increasing intersection
locations; if a new intersection is no later than the previous one,
remove the intervening line. In this slope order a new line can become
minimal only after crossing the last retained line, so the removed
line has no interval of unique minimality. Each line is pushed and
removed at most once. Sorting and construction cost
$O(M\log(M+1))$ operations and $O(M)$ stored numbers.
Binary search in the envelope at $b_i/a_i$, followed by multiplication
by $a_i>0$, gives equation~\eqref{eq:affine-common-envelope}.
All coordinate queries cost $O(m\log(m+1))$.

\paragraph{Common endpoint order.}
If both endpoints have the same stable order, every adjacent mass
difference in that order is affine and nonnegative at both endpoints.
It is nonnegative throughout; an interior zero forces the difference
to be identically zero, when the ID rule already agrees. Thus one
order $\pi$ holds everywhere. Compute all prefix coefficients once,
sort the at most $m-1$ interior zeros of nonconstant prefix gaps,
and find exact and one-sided covering ranks by binary search in the
prefix arrays. There are $O(m)$ normalizer records. The sweep and
shared envelope now take $O(m\log(m+1))$ operations and $O(m)$ space.
Token $\pi_r$ is retained exactly where $F_{r-1}<0$.
An affine gap is negative on the entire closed interval exactly when
both endpoints are negative, and is negative somewhere exactly when
an endpoint is negative. The universal and possible sets are therefore
the prefixes of lengths $\min\{k(0),k(1)\}$ and
$\max\{k(0),k(1)\}$, respectively.

\paragraph{Encoding and reduction.}
Write the rational coefficients as $p_r/q_r$ with positive integer $q_r$.
Scaling by $D=\prod_s q_s$ gives integers
$p_r\prod_{s\ne r}q_s$, whose magnitude bit lengths are at most
$\operatorname{bits}(p_r)+\sum_{s\ne r}\operatorname{bits}(q_s)$.
Here $\operatorname{bits}$ is magnitude bit length, with one bit for zero.
Summing at most $m+1$ scaled coefficients
adds at most $\lceil\log_2(m+1)\rceil$ bits.
Crossings are ratios of coefficient differences; coverage roots are
ratios of affine prefix coefficients after multiplying by the threshold
denominator. Continued masses, line coefficients and intersections
are bounded-depth rational expressions in those quantities and sums
of at most $m$ input coefficients. Later events do not recursively
substitute earlier roots into new coefficient polynomials. All
intermediate bit lengths are consequently polynomial.
The arithmetic bounds make no unit-bit-cost or latency claim.
Finally, removing a certified never-retained coordinate leaves the
retained prefix unchanged at each parameter. Adding its affine mass
to $E(t)$ preserves the original threshold, proving the stated
full-vocabulary compression.

\subsection{Boundary for Rounded Affine Hidden States}
\label{sec:rounded-affine-boundary}

\begin{proposition}[Precision-dependent events on an affine hidden family]
\label{prop:rounded-affine-events}
Fix $\rho=\ell/q$ with integers $1\le\ell<q$ and precision $p\ge5$.
Use nearest-even rounding $\operatorname{RN}_p$ with sufficient exponent
range, ascending original-ID ties, exact prefix/total comparisons,
and no external mass. There is a one-parameter affine hidden family
in $\mathbb R^2$ and a fixed
$q$-row head whose exact-logit order never changes, but whose nucleus
support changes at least $2^{p-3}$ times on its stored-input grid under
$w_i=\operatorname{RN}_p(\exp(\operatorname{RN}_p(D_i)))$.
The dimension can be padded by zeros. At $p=24$, $q=10$ and
$\rho=9/10$, the construction is admitted by the P24E target at
temperature one and has $2^{21}$ support changes.
\end{proposition}
\begin{proof}
Put $\Delta=2^{-(p-1)}$, $M=2^{p-3}$ and
$t_k=1+k\Delta$ for $0\le k\le M$. Take
$h_k=(t_k,1)$, rows $1,\ldots,q-1$ equal to $(1,0)$, and row $q$
equal to $(1,\Delta/2)$. These operands are exactly representable.
The exact dots are $D_i=t_k$ for $i<q$ and
$D_q=t_k+\Delta/2>t_k$, with constant order. The latter dot is
midway between adjacent $p$-bit values, so its nearest-even rounding
is $t_k$ for even $k$ and $t_k+\Delta$ for odd $k$.

All rounded logits lie in $[1,5/4]$. Their exact exponentials lie
strictly between $5/2$ and $15/4$; the latter bound follows, for example,
from the exponential series and $n!\ge2\,3^{n-2}$ for $n\ge2$.
The $p$-bit spacing in this mass binade is $2\Delta$.
For odd $k$,
\[
 e^{t_k+\Delta}-e^{t_k}
 =e^{t_k}(e^\Delta-1)>2\Delta.
\]
Consequently the two exponentials cannot round to the same mass.
Write their rounded masses as $m$ and $m+\varepsilon$;
then $0<\varepsilon<m$, since both lie in $(2,4)$.

At even $k$ all masses are equal and the retained support is
$\{1,\ldots,\ell\}$. At odd $k$, row $q$ is first and a prefix
of length $\ell$ covers the threshold:
\[
 \ell m+\varepsilon\ge(\ell/q)(qm+\varepsilon).
\]
If $\ell\ge2$, its predecessor prefix fails because
$(\ell-1)m+\varepsilon<\ell m+(\ell/q)\varepsilon$;
this follows from $(1-\ell/q)\varepsilon<m$.
For $\ell=1$, the empty prefix fails directly.
Thus the odd support is $\{q,1,\ldots,\ell-1\}$.
Adjacent stored inputs have different supports, yielding $M$ changes.
\end{proof}

The input description has size polynomial in $p$ for fixed $q$.
Thus explicit event enumeration need not have a precision-independent
polynomial bound after replacing affine masses by rounded affine
hidden states. This is not a lower bound on arbitrary implicit
algorithms: the displayed parity pattern itself has a short
description. Nor does the construction assert reachability by a
trained backbone. The affine-mass theorem retains its stated scope.
Before rounding, all mass vectors in the construction differ only by
a common positive scale, so their nucleus law is constant.

\paragraph{An order enclosure on the stored family.}
The same construction admits a short description of some of its
probability bounds despite the many changes of support. Set $p=24$,
$q=10$, $\ell=9$. Write $a$ for the common mass of rows 1--9 and $b$
for the mass of row 10. The exact dot difference has a fixed sign,
and every operation in the admitted positive-temperature dot-to-mass
map is monotone, so $a\le b$. Equality must remain possible under
rounding. At both endpoints of the stored grid the rows tie.
Monotonicity gives identical marginal intervals $[L,U]$ for all ten
rows, with $2<L<U<4$. These facts give a rational outer polytope
$L\le a\le b\le U$.

In the independent marginal box any one row can be excluded by setting
it to $L$ and the other nine to $U$. In the polytope, a tie retains
rows 1--9. For $b>a$ the prefix contains row 10 and rows 1--8 since
$b+7a<0.9(b+9a)\le b+8a$. Thus rows 1--8 each have floor
$L/(8L+U)$, attained on the outer polytope at $(L,U)$, and rows 9
and 10 have floor zero. Using the endpoint masses gives a total floor
of $91{,}210{,}400/105{,}849{,}959$, about $0.861695$, compared with
zero for the box. Attainment at $(L,U)$ is a statement about the
enclosure. A direct prefix calculation using the same equalities gives
the same answer. The companion checks 1,024 stored states, including
529 ties, against this bound. Tightness on trained heads and the cost
of finding such relations there remain open.

\section{Finite-Grid Affine Certificates}
\label{sec:finite-grid-proof}

On an open support cell $(l,r)$, all retained prefix masses and $C$ are
affine, with $C>0$ on its closure. The increasing substitution
\[
 s=\frac{(t-l)C(r)}{(r-l)C(t)},\qquad
 \frac{ds}{dt}=\frac{C(l)C(r)}{(r-l)C(t)^2}>0
\]
makes $x=KA_i/C$ and $y=KB_i/C$ affine in $s\in(0,1)$, with their
continued endpoint values. Put $d=y-x>0$ and
$h=\lfloor\min\{d(0),d(1)\}\rfloor$. Since
$\lfloor d\rfloor\le\lceil y\rceil-\lceil x\rceil\le\lceil d\rceil$,
the open-cell minimum is $h$ or $h+1$. Restrict to the nonempty open
interval $I=\{s:d(s)<h+1\}$; outside it counts are at least $h+1$.

If $x(I)$ contains an integer strictly between its endpoint values,
approaching that integer from above yields count $h$: the strict
width margin ensures $\lceil y\rceil\le\lceil x\rceil+h$ nearby.
Otherwise $\lceil x\rceil$ is constant on $I$. The minimum of
$\lceil y\rceil$ is its constant value when $y$ is constant, and
$\lfloor\min\{y(\inf I),y(\sup I)\}\rfloor+1$ otherwise, because the
smaller endpoint is approached from above. Subtract the constant
$\lceil x\rceil$. These bounded-depth rational and quotient operations
cover constant CDF endpoints, excluded integer endpoints and unattained
width infima without enumerating $K$ crossings.

Evaluate actual event points separately. A nonuniversal token has zero
count at a compatible completion that excludes it. Minima over the
complete partition therefore give the sharp integer vector, proving the
operation bound in Proposition~\ref{prop:finite-grid-affine}.
The required prefix coefficients fit the existing event-construction
bound. Initialize every token's affine predecessor sum in $O(m)$ work.
Exchanging adjacent tokens changes only their two predecessor sums,
using a constant number of coefficient additions. At a simultaneous
crossing, pass from left order through stable ID order to right order.
Each nonidentical crossing pair is exchanged at most once in these
two transitions; identical affine coordinates retain ID order.
Thus all exchanges total $O(m^2)$. Coverage changes alone leave these
global predecessor sums unchanged. After the membership pass, replaying
the sweep supplies each universal token's prefix coefficients within
the same $O(m^2\log(m+1))$ construction bound. Evaluate the $J$ tokens
per record and retain only their running minima, without storing an
$m$-by-$L$ prefix table. If $J=0$, only the stated output work remains.
The complete common-order partition has $O(m)$ records and can be
streamed with prefix coefficients and the $J$ running minima.
The pointwise interval-length bound gives
$q_i\ge\lfloor Kc_i^{\rm aff}\rfloor$. Along parameters approaching
$c_i^{\rm aff}$, eventually $KP_i<\lfloor Kc_i^{\rm aff}\rfloor+1$;
the corresponding count is at most that integer, proving the upper
bound. The finite set of possible integer counts has an attained minimum
even when the continuous infimum is unattained. Rational support events
and bounded-depth cell calculations have polynomial bit lengths in the
input encoding and $\log K$.

For a support of size $k$, let $F_r$ be its exact categorical CDF and
$e_r=\lceil KF_r\rceil-KF_r$, so $e_0=e_k=0$ and $0\le e_r<1$.
The distance between the specified grid law and that categorical law is
\[
 \operatorname{TV}
 =\frac{1}{2K}\sum_{r=1}^k|e_r-e_{r-1}|
 \le\min\{1,\lfloor k/2\rfloor/K\}.
\]
Merging consecutive rises and falls leaves at most $\lfloor k/2\rfloor$
positive excursions, each of height below one. This elementary bound
quantifies a target difference; it does not identify the two laws.

\section{Numerical Enclosures and Admission}
\label{sec:implementation}
\label{sec:numeric-details}

\subsection{Dense Reference and BF16 Reduction}
\label{sec:bf16-screen}

The dense reference for equation~\eqref{eq:p24e-target} screens the exact
dot by binary64 accumulation. Binary32 products require at most 48
significant bits and are exactly representable in binary64. Products
and rounded partial sums lie on the $2^{-298}$ lattice; with
$d\le10^6$, neither binary64 underflow nor overflow is possible.
Assume nearest-even binary64 additions or FMAs, at most $d$ rounded
accumulations along each input-product path, and no lower-precision
substitution. For $u_{64}=2^{-53}$, the standard accumulation
bound~\citep{higham2002} gives
\[
 |\widehat D_i^{(64)}-D_i|
 \le\frac{du_{64}}{1-du_{64}}\sum_j|W_{ij}h_j|
 \le2du_{64}\|W_{i,:}\|_2\|h\|_2.
\]
Evaluate norms and interval endpoints outward. If both endpoints round
to the same finite binary32 bit pattern, monotonicity certifies
$\operatorname{RN}_{32}(D_i)$; otherwise an exact dyadic dot and
nearest-even rounding resolve the ambiguity, including signed
underflow, ties and carry. The second RN32 operation and certified
exponential conversion complete the target. A one-thread BLAS and
an environment gate do not by themselves verify the assumed
accumulation graph.

The direct selected-row implementation removes the gathered binary64
matrix copy. It reads the owned, read-only widening of the admitted
binary32 head, with four eight-lane binary64 FMA accumulators per row.
For admitted dimensions divisible by 64, each product path has at most
$d/32+5\le d$ rounding sites. The preceding product-lattice and
absolute-sum bounds exclude binary64 underflow and overflow, so the same
outward $2du_{64}$ norm radius applies. Bitwise agreement of the RN32
endpoints, or the preserved exact fallback, supplies the identical target.
This argument requires the owned binary32-origin operands; the raw pointer
entry is not a certificate for arbitrary binary64 arrays. The matched
BF16 acquisition control receives the same selected-row implementation.

The faster screen admits normal BF16 operands or signed zeros,
rejects nonzero subnormals, and pads with zeros to a width
$d'\le2^{20}$ divisible by 128. Four interleaved AVX512 BF16
accumulator vectors are combined as $(a_0+a_1)+(a_2+a_3)$ and
reduced by a balanced 16-lane tree. The specified VDPBF16PS operation
uses two ordered FP32 FMAs per pair with nearest-even rounding and
forced subnormal flushing~\citep{intel2026sdm}.

\begin{proposition}[Fixed-graph dot enclosure]
\label{prop:bf16-screen}
Let $u=2^{-24}$, $\nu=2^{-126}$, $m=d'/64+6$ and
$\gamma_m=mu/(1-mu)$. Under the stated input and operation contract,
excluding overflow,
\begin{equation}
 |\widehat D_i-D_i|
 \le\gamma_m\|W_{i,:}\|_2\|h\|_2+
             \frac{(d'+63)\nu}{1-mu}.
 \label{eq:bf16-enclosure}
\end{equation}
\end{proposition}
\begin{proof}
Every local result has the form $y(1+\delta)+\epsilon$ with
$|\delta|\le u$ and $|\epsilon|\le\nu$, covering flushing and
gradual underflow. The operand gate excludes suppression of a
nonzero input. Each of 64 scalar lanes has $d'/64$ FMA updates
followed by two vector-addition and four lane-reduction levels.
Product paths have depth at most $m$; there are $d'$ FMA, 48
vector-addition and 15 lane-addition error sites. Expanding the graph
gives product coefficient error at most $\gamma_m$ and absolute-error
amplification at most $(1+u)^m\le(1-mu)^{-1}$.
The triangle and Cauchy--Schwarz inequalities prove the bound.
\end{proof}

For an admitted vector $x$, let $\widehat s$ be the sequential
binary64 sum of its exact squares and $\eta=2d'u_{64}<1$.
Then $\widehat s\ge(1-\eta)\|x\|_2^2$. A valid upper norm is
\[
 \|x\|_2^\uparrow=
 \operatorname{up}_{64}\!\left[
 \sqrt{\operatorname{up}_{64}\!
   \left(\widehat s/\operatorname{down}_{64}(1-\eta)\right)}\right],
\]
where each displayed operation is first rounded to nearest and
$\operatorname{up}_{64}$ or $\operatorname{down}_{64}$ then moves
one representable value toward the indicated infinity; an all-zero
vector uses zero. Before projection, the upward evaluation of
$(1+\gamma_m)\max_i\|W_{i,:}\|_2^\uparrow\|h\|_2^\uparrow$
plus the additive error in \eqref{eq:bf16-enclosure} must be at most
the largest finite binary32 value. The same bound covers every
partial graph and excludes a first overflow.

\subsection{Coarse Quantized Enclosures}
\label{sec:coarse-enclosure}

The progressive screen quantizes each weight row to a signed 8-, 10- or
12-bit dyadic representation $\widehat W_i$ and the hidden vector to
a signed 16-bit dyadic representation $\widehat h$, using
nearest-even rounding. The packed dot is accumulated exactly under
checked integer bounds. No independence assumption on quantization
errors is needed:
\[
 W_i h-\widehat W_i\widehat h
 =(W_i-\widehat W_i)h+\widehat W_i(h-\widehat h).
\]
Thus an outward radius is
\begin{equation}
 \|W_i-\widehat W_i\|_2^\uparrow\|h\|_2^\uparrow+
 \|\widehat W_i\|_2^\uparrow\|h-\widehat h\|_2^\uparrow.
 \label{eq:one-pass-dot-radius}
\end{equation}
Exact dyadic sums of squares and upward square-root bounds supply
these norms. Checked nonsaturating integer accumulation, including
bounded partial sums before int32-to-int64 flushing, is part of the
kernel contract. A numerical precision label alone would not
establish containment. Both coarse and BF16 intervals pass through
the same monotone target conversion, and their coordinatewise
intersection contains the exact target even when neither interval
contains the other.

Historical packed-8-bit and fused-constructor implementations retain their
bytewise decompositions, exact rounding/norm arguments, integer overflow
bounds and fallback checks in the companion. They were development and
preparation studies, not the new shared-$C_0$ execution method. Neither
narrower storage nor cheaper construction established competitive
complete generation.

\subsection{Conversion and Public Entry}
\label{sec:numerical-admission}
\label{sec:public-entry}

Monotonicity propagates dot intervals through both RN32 operations.
The retained SIMD converter encloses the exponential by outward range
reduction, a degree-8 polynomial with a remainder bound, four outward
squarings and exact power-of-two scaling. Equal RN24 roundings of
its endpoints certify a mass; ambiguous cases use the exact converter.
That enclosure implementation and its constants are additional
numerical dependencies, rather than consequences of the box theorem.
All matched dense and screened arms receive the same conversion
improvement.

The checked MPFR adapter~\citep{mpfr2025manual} uses precision 24 with
\texttt{MPFR\_RNDN}, exact import of the admitted RN32 argument, and exponent limits
$\mathrm{emin}\le-995$, $\mathrm{emax}\ge996$. These cover the
argument and exponential-output ranges on $[-690,690]$. It checks
positive finite output and an unchanged exit range. The historical
implementation does not additionally compare a fallback value with the
rounded enclosure. It does not modify the caller's range; range
preservation does not imply preservation of sticky
flags. Concurrent external range mutation is excluded.

On x86, admission independently checks nearest-even rounding and
all six exception-mask bits in both the x87 control word and MXCSR,
with FTZ and DAZ disabled. Compiler reassociation and contraction are
disabled for the fixed graph. The BF16 instruction's own forced
flushing is already covered by \eqref{eq:bf16-enclosure}.
The corrected public entry checks environment, dimensions, operand
domain, preparation compatibility and exact control types before
preparation or random-state consumption. Dense evaluation admits
finite binary32 operands; the BF16 and quantized paths require normal
BF16 values or signed zeros. For a nonzero quantized hidden vector,
the common-lattice coefficients
$H_j=\sigma_jM_j2^{e_j-e_{\min}}$, $128\le M_j\le255$, satisfy
$\max_j|H_j|<2^{62}$ exactly when $e_{\max}-e_{\min}\le54$.
An all-zero vector is handled separately.

Native integer interfaces validate $V\le10^6$ and reduced rational
$0<p\le q\le1000$ for $\rho=p/q$ before narrowing, together with
dimensions, flattened-index products, signed accumulation bounds and
declared precision, exponent and shift limits. An aggregate adapter
may restrict further to $p<q$. These are implementation domains;
the mathematical theorems have no such denominator cap.
Binary endpoints are decoded exactly; checked 128-bit arithmetic is
used only when sufficient and GMP handles larger quantities.
Unsupported static inputs fail preparation. An online screen failure
uses the exact dense path only if its reference contract remains
valid; otherwise it is a failure and all incurred work is charged.

These contracts distinguish mathematical containment from finite
implementation qualification. Corrected entry guards and static
successors do not retroactively replace the code used for historical
timings. Environment probes do not establish erroneous outputs in
otherwise valid historical runs, nor do they prove every compiler,
processor or external-library execution.

\subsection{Rounding Padding for Aggregate Envelopes}
\label{sec:aggregate-rounding}
\label{sec:aggregate-family-supp}

The acquired linear identity constrains exact dots, not their rounded
values. For $D_i\in[L_i,U_i]$ put
$M_i=\max\{|L_i|,|U_i|\}$, $u=2^{-24}$ and $\tau=2^{-150}$.
Finite nearest-even binary32 rounding satisfies
$|\operatorname{RN}_{32}(x)-x|\le u|x|+\tau$, including underflow.
For admitted positive exact temperature $T$, let
\[
 a_i=uM_i+\tau,\qquad
 \epsilon_i=a_i/T+u(M_i+a_i)/T+\tau.
\]
The two RN32 operations give $z_i\le D_i/T+\epsilon_i$.
When $0\le\epsilon_i\le1/2$, normal RN24 relative error is at most
$u$, and $e^\epsilon\le1+2\epsilon$, so
\begin{equation}
 w_i\le A_i e^{D_i/T},\qquad A_i=(1+u)(1+2\epsilon_i).
 \label{eq:aggregate-rounding-envelope}
\end{equation}
All constants are rational functions of binary endpoints and exact $T$.
If rational $E_{Li}\ge e^{L_i/T}$ and $E_{Ui}\ge e^{U_i/T}$ are certified
real-exponential upper endpoints, convexity gives the affine envelope
\[
 q_i(x)=A_i\frac{(U_i-x)E_{Li}+(x-L_i)E_{Ui}}{U_i-L_i}
 \ge A_i e^{x/T}\quad (L_i<U_i).
\]
A singleton uses the constant $A_iE_{Li}$. Admission additionally
checks nonnegative slopes, finite positive scaled endpoints and
$q_i(L_i)\ge\ell_i$. Convex exponential chords are established
tools~\citep{wei2023convex}; the displayed padding accounts for
this target's roundings. Chords through already rounded endpoint
masses alone do not bound the intervening discontinuous target.
Exact aggregate acquisition checks row-sum and dot partial-sum
capacities before native arithmetic.

\section{Native Statewise Compatibility and Sequence Laws}
\label{sec:native-statewise}

The declared native comparison uses the pinned CPU build
\texttt{torch==2.15.0+cpu}, commit
\texttt{d0f2af8b66b20da4baa50644c0cd3f887a2eae2e}~\citep{pytorch2026pinned}.
Its one-sample CPU binary64 multinomial route draws exponential
variates, forms rounded weight/variate scores and returns the first
maximizer in retained-prefix order. It is not an inverse-CDF draw.
The exponential kernel uses the low 53 bits of two concatenated
MT19937 outputs and the transform $-\log1p(-u)$, allowing $u=0$.
Zero variates, infinities, score ties and generator-state semantics
are consequently part of the operation contract. The source's seed
initialization uses the low 32 bits; a recorded full seed does not
establish an independent uniform state law.

\begin{proposition}[Compatibility with a supplied native operation]
\label{prop:native-statewise}
Fix a positive finite binary64 CPU weight vector $w$ stored contiguously
in one dimension with $1\le |w|\le 2^{24}$, its retained token order and
a valid pre-call state of the matching CPU generator. Use the admitted
native one-sample operation with
\textnormal{\texttt{replacement=False}}.
Assume inference mode and matching exponential-kernel, rounded-division
and first-index argmax semantics. An adapter that draws the same
exponential vector once, certifies winners by valid score intervals,
and otherwise completes division and argmax on those held variates
returns the same token and post-call generator state.
\end{proposition}
\begin{proof}
For finite bounds $0\le\ell_i\le w_i\le u_i$ and positive $E_i$,
monotone rounded division gives
\[
 L_i=\operatorname{RN}_{64}(\ell_i/E_i)
 \le\operatorname{RN}_{64}(w_i/E_i)
 \le U_i=\operatorname{RN}_{64}(u_i/E_i).
\]
Index $j$ is the native first maximizer whenever
$L_j>U_i$ for $i<j$ and $L_j\ge U_i$ for $i>j$.
The asymmetric comparisons preserve every tie, including infinity.
Any unresolved or exceptional case performs the complete native
operation on the same held $E$. In particular, a zero denominator
requires fallback: an earlier positive denominator may also yield
an overflowing infinite score. Both paths therefore select the same
winner. Identical single-kernel consumption and no further random
draws give identical final generator states.
\end{proof}

The implemented refinement budget is the integer eight, checked with
the admitted tensor and gradient context before randomness. The proof
is conditional on operation semantics and does not require IID
internal generator words. Replacing only this final operation in a
deterministic autoregressive system preserves trajectories by
induction from a common model/cache state and generator state.
Finite output and state-byte checks support that declared contract;
they do not verify every seed or prove equality with P24E or an ideal
categorical law. Complete supplied weights are a prerequisite.

\subsection{Conditional Transfer to Sequences}
\label{sec:conditional-sequence}

For an integer $H\ge1$, let $P_t(\cdot\mid h)$ and $Q_t(\cdot\mid h)$ be the specified
history-conditional kernels for two length-$H$ laws on a common
finite alphabet, and put
$\delta_t(h)=\operatorname{TV}(P_t(\cdot\mid h),Q_t(\cdot\mid h))$.
Extend kernels arbitrarily at histories of zero probability when
needed. Replacing one kernel at a time, with the first $t-1$ kernels
from $P$ and the common remaining suffix from $Q$, gives
\[
 \operatorname{TV}(P_{1:H},Q_{1:H})
 \le\min\!\left\{1,\sum_{t=1}^H
       \mathbb E_{h\sim P_{<t}}\delta_t(h)\right\}.
\]
For each replacement, conditioning on the common prefix bounds the
one-step discrepancy by $\delta_t(h)$, and the common suffix cannot
increase total variation. Triangle inequality proves the display.
If deterministic $\epsilon_t\in[0,1]$ bound $\delta_t$ at every common
reachable prefix, sequential maximal coupling~\citep[Proposition~4.7]{levin2017markov}
instead gives
$\operatorname{TV}\le1-\prod_t(1-\epsilon_t)$: conditional on agreement
so far, the next mismatch probability is at most $\epsilon_t$.
These are kernel-based transfer bounds, not consequences of marginal
agreement. For example, independent fair bits and one fair bit
repeated $H$ times have identical single-position marginals but
sequence distance $1-2^{1-H}$. A continuing seeded program's kernels
integrate the posterior generator state given history; reset-seed
fixed-input probes do not supply them.

\section{Prior Empirical Protocols and Evidence Scope}
\label{sec:empirical-protocol}

\subsection{Sources, Targets and Verification}

BoolQ studies \citep{clark2019boolq} exclude known article identities and
normalized title, passage and question matches (NFKC, case folding,
underscore replacement and whitespace collapse). This is project-record
disjointness, not semantic or pretraining independence. Repeated states,
checkpoints and timing blocks add no source units. The companion binds
plans, available inputs, outcomes, code and failures; reconstruction does
not regenerate outputs or establish timing on another host.

Pinned revisions are SmolLM2-135M Base/Instruct
\citep{allal2025smollm2} and Qwen2.5-0.5B-Instruct
\citep{qwen2025technical}, respectively:
\begin{quote}\ttfamily
93efa2f097d58c2a74874c7e644dbc9b0cee75a2\\
12fd25f77366fa6b3b4b768ec3050bf629380bac\\
7ae557604adf67be50417f59c2c2f167def9a775
\end{quote}
The prior campaigns use Torch 2.15.0+cpu, Transformers 5.23.0, NumPy
2.3.5, BF16 eager attention, explicit positions, left padding and one
numerical thread on an AMD EPYC 9V74. Installation, compiler, execution
and admission-entry records remain separate; another environment needs
renewed qualification. P24E rounds exact operand dots to RN32, applies
the declared temperature and RN24 exponential, then an exact rational
nucleus with original-ID ties. BF16-logit native references do not share
this law. The original continuation task followed observed yes/no
outcomes; later replication froze its prompt beforehand. Earlier native-
history P24E evaluations are off-policy and retain every EOS absence.

\subsection{Certificate and Correlation Checks}
\label{sec:affine-evaluation-support}
\label{sec:source-sensitivity}
\label{sec:heldout-acquisition}

For stored dyadic endpoint vectors $x,y$ with totals $S_x,S_y$, the
affine representation uses $a_i=x_iS_y$ and $b_i=y_iS_x-x_iS_y$,
retaining all 49,152 coordinates and IDs. The comparator combines the
three bounds in Section~\ref{sec:affine-controls}. Independent exact-dyadic
recomputation decodes all 64 endpoint arrays and reproduces every family
without importing the producer oracle. Full rows, six exact ties and
per-source comparisons remain in the companion; reported implementation
times exclude acquisition and do not compare algorithms fairly.

Source deletion jointly removes checkpoints, tasks, precisions and rounds.
Development's largest article accounts for 21.276\% of scalar time;
round-deletion ratios are 28.953--29.251. All sixteen article-averaged
affine gains are positive, the largest contributing 14.111\%; this is
not new-source replication. Direct/full causal paths and heads were
checked before capture. Twenty-four batch-four calls acquire 96 states
without sampling; the pre-timing admission-guard amendment leaves all
192 boxes byte-identical. The certificate schedule has 1,536 measured
calls, two global warmups and no replacements. Independent strict-cell,
selected-query, affine and grid checks retain their exact inputs,
boundary witnesses and counts in the verification ledger. These finite
checks supplement the proofs.

\subsection{Historical Evidence and Reproduction Boundaries}
\label{sec:historical-evidence}
\label{sec:empirical-validation}
\label{sec:active-protocol}
\label{sec:batched-protocol}

The companion's study-level map distinguishes original raw outcomes,
metadata only, new execution on saved inputs, fresh model experiments
and inherited unverified reports. Recovered historical BoolQ head logs
contain 256 completed sessions, 20,480 calls, 512 warmups and 28 separately
retained interrupted calls. Their frozen competitive criterion was not
met. The progressive records preserve all 24 EOS absences. Older scoring
and truncation contracts are not pooled with strict yes/no evaluation.

Original complete-stratum and SQuAD outcome/bootstrap files, numerical
fidelity states, continuing native streams, later-state/aggregate arrays
and the 1,020 supplied-weight captures were not recovered. The associated
historical numerical tables and reported extrema are archived with
explicit unverified status; they are not evidence for this paper's
current empirical conclusions. Printed-count arithmetic and a new
component qualification do not verify the missing observations. This
repairs the former overbroad completeness claim without pretending to
restore the lost history. SQuAD and WikiText source metadata remain
attributed to \citet{rajpurkar2018squad2,merity2017pointer}.

Prior acquisition and generation studies bind source exclusions, source
seeds, timing boundaries, stopping, failures and matched controls in their
original plans. For the prior batched study, 152 known articles are
excluded before the 128-article panel is selected. Token generation uses
full untruncated prompts, explicit positions, actual eager BF16 forward
calls, left padding and EOS-or-eight-token stopping. Historical batch
cost divided by four is amortized cost, not individual response latency.
Its label scoring, text decoding and process/provenance work are outside
that timer; the new protocol below has its own boundary. Within-source
seeds, checkpoints and repeated blocks do not add independent articles.
Earlier native-history P24E states are off-policy and cannot establish
native-law identity.

All nine source files used to audit the exact Torch build were recovered
from its matching Git commit or hashed wheel and match their historical
SHA-256 identities. Four differing repository headers are not substituted
for the exact packaged headers. The raw files, official provenance,
diffs and verification script are supplied. This verifies source-byte
identity, not every historical execution or an entire operating-system
image. Pinned public checkpoints and environment wheels have explicit
recovery instructions; new hardware or compiler builds require numerical
qualification before performance conclusions transfer.

\subsection{Shared-Acquisition Confirmation Protocol}
\label{sec:shared-protocol}

The implementation, source filters, scoring, original analysis and gates
were frozen before selecting or executing the confirmation panel. Sequential
rejection draws select indices uniformly without replacement under the
uniform-bit assumption; every requested width and returned value is
preserved. The frame excludes known project article hashes and available
normalized title, context and question matches. This does not establish
semantic independence or absence from pretraining. Model revisions match
the earlier studies exactly; all three full checkpoint and output-head
hashes were verified after fresh recovery. The WikiText test parquet and
dataset card are pinned to revision
\texttt{b08601e04326c79dfdd32d625aee71d232d685c3}.

Every timing batch begins with raw prompt text and fresh per-request RNGs.
Explicit positions, left padding and actual eager BF16 forward calls
produce its own KV cache and hidden states; no arm reuses another arm's
backbone output. Inactive rows are masked until the batch stops, and only
active rows enter the head/screen. Tokenization, padding, acquisition,
sampling, ordinary audit buffers, output decoding and cache teardown are
timed. Source hashing, disk persistence and strict label scoring are
outside the online timer. Each arm owns measured construction, an
eight-token warmup on four previously exposed sources, and cleanup. The
same observed common model/tokenizer load and head-byte admission are
charged once to each arm's declared lifetime; this is not four separately
measured cold starts. Quality uses one previously exposed source per
warmup batch and is not pooled with performance observations.

Online batch duration, amortized cost per request, each request's observed
decoded-text readiness and synchronous batch delivery are recorded
separately. The primary gate requires a complete-cost ratio of at least
1.05 against both scalar $C_0$ and batched dense P24E, every block's online
ratio above one, and both descriptive bootstrap lower endpoints above
one. The scalar A/A total online ratio must lie within two percent of one.
Twenty thousand bootstrap replicates resample the eight whole source
batches with all arms and blocks attached. The 0.025 lower quantile
adjusts the two planned comparisons, but eight clusters do not justify
claiming guaranteed simultaneous coverage. Every cell and adverse block
is retained; failures are not replaced.

For singleton quality, let $N=2371$, $n=256$, and let $H$ count sampled
articles on which the control succeeds and the candidate fails, with
success meaning correctness or validity. If $K$ is the corresponding
unknown number in the fixed frame, then
$H\sim\operatorname{Hypergeom}(N,K,n)$ under the stated randomization.
Set
\[
 U(h)=\max\left\{K\in\{0,\ldots,N\}:\sum_{j=\max(0,n-N+K)}^{\min(h,K,n)}
 \binom Kj\binom{N-K}{n-j}\ge\alpha\binom Nn\right\}.
\]
The tail decreases with $K$. Its inversion gives
$\Pr\{K\le U(H)\}\ge1-\alpha$; candidate benefits are nonnegative, so
the frame risk difference is at least $-U(H)/N$ on that event.
Integer-combination comparisons use exact $\alpha=1/120$ for the
six-endpoint C0 family and $1/240$ for the twelve-endpoint secondary
family. These are separate coverage statements. Noninferiority requires
$U(H)/N<1/50$; nonsignificance of a difference is insufficient.
Every generated token, Python RNG draw, final RNG state, hidden vector,
strict score and attempted execution is retained for independent checks.
Across the nine confirmation jobs, the released arrays matched their
manifest digests and all 3,752 recorded batch digests. All 71,724
hidden rows were linked to their stored request, decoding step and token.

A separately registered secondary analysis retains benefit information.
Let $b$ be the sampled number of candidate successes paired with control
failures. With endpoint error $\alpha=1/240$, define
\[
 L_B=N-U(n-b;\alpha/2),\qquad U_H=U(h;\alpha/2),\qquad
 L_{\mathrm{net}}=(L_B-U_H)/N,
\]
where $U(x;a)$ denotes the same inversion at tail level $a$.
Applying the upper bound to population nonbenefits gives the lower bound
$L_B$; a union bound makes $L_{\mathrm{net}}$ a valid one-sided lower
bound without assuming independent harms and benefits. A second union
bound covers its twelve secondary endpoints at least 95\% simultaneously,
separately from the original families. At a full census it equals the
observed net difference. Splitting $\alpha$ can nevertheless make it weaker
than the original harm-only bound. This addition was frozen after source
selection and during batched timing, before any singleton quality run;
timing tokens already existed, but their quality rows were not inspected
for the amendment. Both methods are reported, with no selection or maximum
over bounds and no change to the original gates.

\subsection{Complete Timing Outcomes and Metric Separation}
\label{sec:shared-timing-details}
The following intervals are the frozen source-batch bootstrap summaries, with every repeated block attached to its source cluster. They are descriptive and conditional on this host and source panel; they are not guaranteed population confidence intervals. The unrounded analysis, all block ratios and deletion sensitivities are supplied in the companion.
\begin{table}[htbp]
\centering\small
\begin{tabular}{llrrr}
\toprule
Model & Task & Scalar/shared & Dense/shared & Native/shared\\
\midrule
Base & WikiText & [1.045, 1.067] & [1.490, 1.535] & [1.017, 1.034]\\
Base & BoolQ & [1.033, 1.051] & [1.248, 1.282] & [1.015, 1.048]\\
Instruct & WikiText & [1.027, 1.060] & [1.421, 1.517] & [0.984, 1.034]\\
Instruct & BoolQ & [0.994, 1.029] & [1.159, 1.222] & [0.986, 1.030]\\
Qwen & WikiText & [1.071, 1.112] & [1.791, 1.868] & [1.086, 1.132]\\
Qwen & BoolQ & [0.986, 1.026] & [1.095, 1.172] & [0.954, 1.080]\\
\bottomrule
\end{tabular}
\caption{Descriptive 0.025--0.975 bootstrap quantile intervals for complete-cost ratios. All six cells are shown, including intervals crossing one.}
\label{tab:shared-ratio-intervals}
\end{table}
\begin{table}[htbp]
\centering\small\setlength{\tabcolsep}{4pt}
\begin{tabular}{llrrrrrr}
\toprule
& & \multicolumn{4}{c}{Generated tokens} & \multicolumn{2}{c}{Mean text readiness (ms)}\\
Model & Task & Scalar & Shared & Dense & Native & Scalar & Shared\\
\midrule
Base & WikiText & 3066 & 3066 & 3072 & 3072 & 3468.475 & 3266.653\\
Base & BoolQ & 768 & 768 & 768 & 768 & 1597.435 & 1542.239\\
Instruct & WikiText & 4900 & 4900 & 4900 & 4825 & 3795.992 & 3627.898\\
Instruct & BoolQ & 522 & 522 & 519 & 522 & 1568.772 & 1556.768\\
Qwen & WikiText & 3072 & 3072 & 2988 & 3072 & 10111.677 & 9357.296\\
Qwen & BoolQ & 276 & 276 & 258 & 279 & 4071.149 & 4075.411\\
\bottomrule
\end{tabular}
\caption{Actual generated-token denominators and individually observed decoded-text readiness across all repeated blocks. EOS is included in generated-token counts. These readiness measurements are not batch duration divided by four.}
\label{tab:shared-tokens-readiness}
\end{table}

\subsection{Complete Singleton Quality Bounds}
\label{sec:shared-quality-details}
Table~\ref{tab:shared-quality-bounds} gives all twelve secondary endpoints. $h,b$ count sampled paired harms and benefits. $L_h$ is the original harm-only finite-frame lower bound; $L_{b-h}$ is the separately frozen paired-net lower bound. Both are in percentage points. Each method has its own twelve-endpoint family with endpoint error allocation $1/240$; the latter splits that allocation equally between its two marginal inversions. Neither the methods nor the primary and secondary families are claimed to have joint 95\% coverage. NI requires the bound to be strictly above $-2$ percentage points. A failed bound is insufficient evidence of noninferiority, not proof of inferiority.
\begin{table}[htbp]
\centering\small\setlength{\tabcolsep}{4pt}
\begin{tabular}{lllrrrrcc}
\toprule
Model & Control & Endpoint & $h$ & $b$ & $L_h$ & $L_{b-h}$ & NI$_h$ & NI$_{b-h}$\\
\midrule
Base & Dense & Correct & 2 & 0 & -3.458 & -3.796 & No & No\\
Base & Dense & Valid & 3 & 0 & -4.133 & -4.429 & No & No\\
Base & Native & Correct & 1 & 0 & -2.784 & -3.079 & No & No\\
Base & Native & Valid & 1 & 0 & -2.784 & -3.079 & No & No\\
Instruct & Dense & Correct & 18 & 38 & -12.020 & -3.037 & No & No\\
Instruct & Dense & Valid & 36 & 46 & -20.287 & -8.857 & No & No\\
Instruct & Native & Correct & 38 & 42 & -21.173 & -11.008 & No & No\\
Instruct & Native & Valid & 53 & 64 & -27.710 & -10.207 & No & No\\
Qwen & Dense & Correct & 20 & 19 & -12.990 & -9.701 & No & No\\
Qwen & Dense & Valid & 2 & 5 & -3.458 & -3.374 & No & No\\
Qwen & Native & Correct & 27 & 33 & -16.238 & -8.899 & No & No\\
Qwen & Native & Valid & 2 & 5 & -3.458 & -3.374 & No & No\\
\bottomrule
\end{tabular}
\caption{All secondary quality comparisons, with the original and additional analyses reported separately. The population is the fixed 2,371-article eligible frame; $n=256$. Raw outputs, source identities, exact integer bounds and unrounded differences are retained in the companion.}
\label{tab:shared-quality-bounds}
\end{table}

\bibliography{references_core}

@book{levin2017markov,
  author = {Levin, David A. and Peres, Yuval},
  title = {Markov Chains and Mixing Times},
  edition = {Second},
  publisher = {American Mathematical Society},
  year = {2017},
  doi = {10.1090/mbk/107},
  url = {https://pages.uoregon.edu/dlevin/MARKOV/markovmixing.pdf},
  note = {With contributions by Elizabeth L. Wilmer}
}

@inproceedings{hewitt2022desmoothing,
  author = {Hewitt, John and Manning, Christopher D. and Liang, Percy},
  title = {Truncation Sampling as Language Model Desmoothing},
  booktitle = {Findings of the Association for Computational Linguistics: EMNLP 2022},
  pages = {3414--3427},
  year = {2022},
  publisher = {Association for Computational Linguistics},
  doi = {10.18653/v1/2022.findings-emnlp.249},

}

@inproceedings{finlayson2024closing,
  author = {Finlayson, Matthew and Hewitt, John and Koller, Alexander and Swayamdipta, Swabha and Sabharwal, Ashish},
  title = {Closing the Curious Case of Neural Text Degeneration},
  booktitle = {International Conference on Learning Representations},
  year = {2024},
  url = {https://proceedings.iclr.cc/paper_files/paper/2024/hash/34899013589ef41aea4d7b2f0ef310c1-Abstract-Conference.html}
}

@techreport{coolen1992ihdr,
  author = {Coolen, F. P. A.},
  title = {Imprecise Highest Density Regions Related to Intervals of Measures},
  institution = {Technische Universiteit Eindhoven},
  type = {COSOR Memorandum},
  number = {92-54},
  year = {1992},
  url = {https://pure.tue.nl/ws/portalfiles/portal/2387114/390183.pdf}
}

@article{woeginger2003interval,
  author = {Woeginger, Gerhard J.},
  title = {On the Approximability of Average Completion Time Scheduling under Precedence Constraints},
  journal = {Discrete Applied Mathematics},
  volume = {131},
  pages = {237--252},
  year = {2003},
  doi = {10.1016/S0166-218X(02)00427-4},
  url = {https://ris.utwente.nl/ws/portalfiles/portal/6704273/Woeginger03on.pdf}
}

@article{buchheim2022robustknapsack,
  author = {Buchheim, Christoph and Henke, Dorothee},
  title = {The Robust Bilevel Continuous Knapsack Problem with Uncertain Coefficients in the Follower's Objective},
  journal = {Journal of Global Optimization},
  volume = {83},
  pages = {803--824},
  year = {2022},
  doi = {10.1007/s10898-021-01117-9},

}

@article{henke2025selection,
  author = {Henke, Dorothee},
  title = {The Robust Bilevel Selection Problem},
  journal = {Open Journal of Mathematical Optimization},
  volume = {6},
  pages = {1--35},
  year = {2025},
  doi = {10.5802/ojmo.40},

  note = {Article 4}
}

@incollection{karp1972reducibility,
  author = {Karp, Richard M.},
  title = {Reducibility among Combinatorial Problems},
  booktitle = {Complexity of Computer Computations},
  editor = {Miller, R. E. and Thatcher, J. W. and Bohlinger, J. D.},
  series = {The IBM Research Symposia Series},
  publisher = {Plenum Press},
  pages = {85--103},
  year = {1972},
  doi = {10.1007/978-1-4684-2001-2_9},

}

@inproceedings{holtzman2020,
  author = {Holtzman, Ari and Buys, Jan and Du, Li and Forbes, Maxwell and Choi, Yejin},
  title = {The Curious Case of Neural Text Degeneration},
  booktitle = {International Conference on Learning Representations},
  year = {2020},
  url = {https://openreview.net/forum?id=rygGQyrFvH}
}

@inproceedings{baharav2024,
  author = {Baharav, Tavor Z. and Kang, Ryan and Sullivan, Colin and Tiwari, Mo and Luxenberg, Eric and Tse, David and Pilanci, Mert},
  title = {Adaptive Sampling for Efficient Softmax Approximation},
  booktitle = {Advances in Neural Information Processing Systems},
  volume = {37},
  year = {2024},
  doi = {10.52202/079017-3733},
  url = {https://papers.nips.cc/paper/2024/hash/d52dbd66219dc4e432e0bd4f9c25c4c3-Abstract-Conference.html}
}

@book{devroye1986,
  author = {Devroye, Luc},
  title = {Non-Uniform Random Variate Generation},
  publisher = {Springer-Verlag},
  address = {New York},
  year = {1986},
  doi = {10.1007/978-1-4613-8643-8},
  url = {https://luc.devroye.org/rnbookindex.html}
}

@inproceedings{allal2025smollm2,
  author = {Ben Allal, Loubna and Lozhkov, Anton and Bakouch, Elie and Mart{\'i}n Bl{\'a}zquez, Gabriel and Penedo, Guilherme and Tunstall, Lewis and Marafioti, Andr{\'e}s and Kydl{\'i}{\v c}ek, Hynek and Srivastav, Vaibhav and Lochner, Joshua and Fourrier, Cl{\'e}mentine and Larcher, Hugo and Burtenshaw, Ben and Zhao, Haojun and Fahlgren, Caleb and Morlon, Mathieu and Piqueres Lajar{\'i}n, Agust{\'i}n and Nguyen, Xuan-Son and Zakka, Cyril and Raffel, Colin and von Werra, Leandro and Wolf, Thomas},
  title = {{SmolLM2}: When Smol Goes Big---Data-Centric Training of a Fully Open Small Language Model},
  booktitle = {Conference on Language Modeling},
  year = {2025},
  url = {https://proceedings.colm.cc/paper_files/paper/2025/hash/474ada926b331d78f06d95e8913111cc-Abstract-Conference.html}
}

@book{higham2002,
  author = {Higham, Nicholas J.},
  title = {Accuracy and Stability of Numerical Algorithms},
  edition = {2},
  publisher = {Society for Industrial and Applied Mathematics},
  address = {Philadelphia},
  year = {2002},
  doi = {10.1137/1.9780898718027},
  isbn = {9780898715217},

}

@manual{mpfr2025manual,
  author = {{The MPFR team}},
  title = {{GNU MPFR}: The Multiple Precision Floating-Point Reliable Library},
  edition = {4.2.2},
  year = {2025},
  month = mar,
  url = {https://www.mpfr.org/mpfr-4.2.2/mpfr.pdf}
}

@misc{mausberg2026verifiedprogress,
  author = {Mausberg, Samuel},
  title = {The Work a Verifier Needs: Certified {Int8} Output Heads That Match a Production Kernel's Rounding},
  year = {2026},
  month = oct,
  howpublished = {Author-hosted preprint},
  note = {PDF dated October 3, 2026; not peer reviewed},
  url = {https://sammausberg.com/research/papers/the_work_a_verifier_needs.pdf}
}

@inproceedings{merity2017pointer,
  author = {Merity, Stephen and Xiong, Caiming and Bradbury, James and Socher, Richard},
  title = {Pointer Sentinel Mixture Models},
  booktitle = {International Conference on Learning Representations},
  year = {2017},
  url = {https://openreview.net/forum?id=Byj72udxe}
}

@inproceedings{rajpurkar2018squad2,
  author = {Rajpurkar, Pranav and Jia, Robin and Liang, Percy},
  title = {Know What You Don't Know: Unanswerable Questions for {SQuAD}},
  booktitle = {Proceedings of the 56th Annual Meeting of the Association for Computational Linguistics (Volume 2: Short Papers)},
  pages = {784--789},
  year = {2018},
  publisher = {Association for Computational Linguistics},
  address = {Melbourne, Australia},
  doi = {10.18653/v1/P18-2124},

}

@article{bringmann2017sampling,
  author = {Bringmann, Karl and Panagiotou, Konstantinos},
  title = {Efficient Sampling Methods for Discrete Distributions},
  journal = {Algorithmica},
  volume = {79},
  pages = {484--508},
  year = {2017},
  doi = {10.1007/s00453-016-0205-0}
}

@inproceedings{mussmann2016mips,
  author = {Mussmann, Stephen and Ermon, Stefano},
  title = {Learning and Inference via Maximum Inner Product Search},
  booktitle = {Proceedings of the 33rd International Conference on Machine Learning},
  series = {Proceedings of Machine Learning Research},
  volume = {48},
  pages = {2587--2596},
  year = {2016},
  url = {https://proceedings.mlr.press/v48/mussmann16.html}
}

@manual{intel2026sdm,
  author = {{Intel Corporation}},
  title = {{Intel} 64 and {IA-32} Architectures Software Developer's Manual, Volume {2C}: Instruction Set Reference, {V}},
  organization = {Intel Corporation},
  year = {2026},
  month = {September},
  note = {Order number 326018-093US; VDPBF16PS, pp. 5-160--5-161},
  url = {https://cdrdv2-public.intel.com/929355/326018-093-sdm-vol-2c.pdf}
}

@misc{qwen2025technical,
  author = {{Qwen Team}},
  title = {{Qwen2.5} Technical Report},
  year = {2025},
  month = jan,
  howpublished = {\href{https://arxiv.org/abs/2412.15115v2}{arXiv:2412.15115v2}},
  doi = {10.48550/arXiv.2412.15115},
}

@misc{xing2025sortingfree,
  author = {Xing, Shanli and Ye, Zihao and Hou, Bohan and Ceze, Luis and Chen, Tianqi},
  title = {Sorting-Free {GPU} Kernels for {LLM} Sampling},
  year = {2025},
  month = mar,
  howpublished = {FlashInfer technical documentation},
  note = {March 10, 2025; software-author technical article},
  url = {https://flashinfer.ai/2025/03/10/sampling.html}
}

@misc{ruiz2026flashsampling,
  author = {Ruiz, Tomas and Qin, Zhen and Zhang, Yifan and Shen, Xuyang and Zhong, Yiran and Wang, Mengdi},
  title = {{FlashSampling}: Fast and Memory-Efficient Exact Sampling},
  year = {2026},
  month = nov,
  howpublished = {\href{https://arxiv.org/abs/2603.15854v4}{arXiv:2603.15854v4}},
  doi = {10.48550/arXiv.2603.15854},
}

@inproceedings{ravfogel2023conformal,
  author = {Shauli Ravfogel and Yoav Goldberg and Jacob Goldberger},
  title = {Conformal Nucleus Sampling},
  booktitle = {Findings of the Association for Computational Linguistics: ACL 2023},
  year = {2023},
  pages = {27--34},
  publisher = {Association for Computational Linguistics},
  doi = {10.18653/v1/2023.findings-acl.3},

}

@inproceedings{ulmer2024nonexchangeable,
  author = {Dennis Ulmer and Chrysoula Zerva and Andr{\'e} F. T. Martins},
  title = {Non-Exchangeable Conformal Language Generation with Nearest Neighbors},
  booktitle = {Findings of the Association for Computational Linguistics: EACL 2024},
  year = {2024},
  pages = {1909--1929},
  publisher = {Association for Computational Linguistics},
  doi = {10.18653/v1/2024.findings-eacl.129},

}

@misc{pytorch2026pinned,
  author = {{PyTorch contributors}},
  title = {{PyTorch} CPU Sampling Implementation},
  year = {2026},
  howpublished = {Version 2.15.0+cpu source for the recorded wheel build},
  url = {https://github.com/pytorch/pytorch/tree/d0f2af8b66b20da4baa50644c0cd3f887a2eae2e/aten/src/ATen}
}

@misc{ji2026decoding,
  author = {Ji, Xiaotong and Tutunov, Rasul and Zimmer, Matthieu and Bou-Ammar, Haitham},
  title = {Decoding as Optimisation on the Probability Simplex: From Top-K to Top-P (Nucleus) to Best-of-K Samplers},
  year = {2026},
  month = feb,
  howpublished = {\href{https://arxiv.org/abs/2602.18292v2}{arXiv:2602.18292v2}},
  doi = {10.48550/arXiv.2602.18292},
}

@inproceedings{chen2025decoding,
  author = {Chen, Sijin and Hagrass, Omar and Klusowski, Jason M.},
  title = {Decoding Game: On Minimax Optimality of Heuristic Text Generation Strategies},
  booktitle = {International Conference on Learning Representations},
  year = {2025},
  url = {https://proceedings.iclr.cc/paper_files/paper/2025/hash/cee2a58f7bd49cc684c8033618b5ee87-Abstract-Conference.html}
}

@article{saad2025random,
  author = {Saad, Feras A. and Lee, Wonyeol},
  title = {Random Variate Generation with Formal Guarantees},
  journal = {Proceedings of the ACM on Programming Languages},
  volume = {9},
  number = {PLDI},
  articleno = {152},
  year = {2025},
  doi = {10.1145/3729251},
  url = {https://arxiv.org/abs/2507.13494}
}

@inproceedings{maddison2014astar,
  author = {Maddison, Chris J. and Tarlow, Daniel and Minka, Tom},
  title = {{A*} Sampling},
  booktitle = {Advances in Neural Information Processing Systems},
  volume = {27},
  year = {2014},
  url = {https://proceedings.neurips.cc/paper_files/paper/2014/hash/937debc749f041eb5700df7211ac795c-Abstract.html}
}

@inproceedings{mussmann2017fast,
  author = {Mussmann, Stephen and Levy, Daniel and Ermon, Stefano},
  title = {Fast Amortized Inference and Learning in Log-linear Models with Randomly Perturbed Nearest Neighbor Search},
  booktitle = {Proceedings of the 33rd Conference on Uncertainty in Artificial Intelligence},
  series = {Proceedings of Machine Learning Research},
  volume = {R15},
  pages = {371--380},
  year = {2017},
  url = {https://proceedings.mlr.press/r15/mussmann17a.html}
}

@inproceedings{wei2023convex,
  author = {Wei, Dennis and Wu, Haoze and Wu, Min and Chen, Pin-Yu and Barrett, Clark and Farchi, Eitan},
  title = {Convex Bounds on the Softmax Function with Applications to Robustness Verification},
  booktitle = {Proceedings of the 26th International Conference on Artificial Intelligence and Statistics},
  series = {Proceedings of Machine Learning Research},
  volume = {206},
  pages = {6853--6878},
  year = {2023},
  url = {https://proceedings.mlr.press/v206/wei23c.html}
}

@misc{park2026qrita,
  author = {Park, Jongseok and Kim, Sunga and Cheung, Alvin and Stoica, Ion},
  title = {{Qrita}: High-performance Top-$k$ and Top-$p$ Algorithm for GPUs using Pivot-based Truncation and Selection},
  year = {2026},
  month = nov,
  howpublished = {\href{https://arxiv.org/abs/2602.01518v4}{arXiv:2602.01518v4}},
  doi = {10.48550/arXiv.2602.01518},
  url = {https://arxiv.org/html/2602.01518v4}
}

@book{boyd2004convex,
  author = {Boyd, Stephen and Vandenberghe, Lieven},
  title = {Convex Optimization},
  publisher = {Cambridge University Press},
  year = {2004},
  isbn = {9780521833783},
  url = {https://web.stanford.edu/~boyd/cvxbook/bv_cvxbook.pdf},
  note = {Example 3.6 and Sections 3.4, 4.3.2 and 5.1.3}
}

@inproceedings{clark2019boolq,
  author = {Clark, Christopher and Lee, Kenton and Chang, Ming-Wei and Kwiatkowski, Tom and Collins, Michael and Toutanova, Kristina},
  title = {{BoolQ}: Exploring the Surprising Difficulty of Natural Yes/No Questions},
  booktitle = {Proceedings of the 2019 Conference of the North American Chapter of the Association for Computational Linguistics: Human Language Technologies, Volume 1 (Long and Short Papers)},
  year = {2019},
  month = jun,
  publisher = {Association for Computational Linguistics},
  pages = {2924--2936},
  doi = {10.18653/v1/N19-1300},

}

@inproceedings{kempton2025local,
  author = {Kempton, Tom and Burrell, Stuart},
  title = {Local Normalization Distortion and the Thermodynamic Formalism of Decoding Strategies for Large Language Models},
  booktitle = {Findings of the Association for Computational Linguistics: EMNLP 2025},
  year = {2025},
  month = nov,
  publisher = {Association for Computational Linguistics},
  address = {Suzhou, China},
  pages = {22216--22231},
  doi = {10.18653/v1/2025.findings-emnlp.1210},

}

@inproceedings{lorberbom2021generalized,
  title={Learning Generalized {Gumbel}-max Causal Mechanisms},
  author={Lorberbom, Guy and Johnson, Daniel D. and Maddison, Chris J. and Tarlow, Daniel and Hazan, Tamir},
  booktitle={Advances in Neural Information Processing Systems},
  volume={34},
  year={2021},
  url={https://proceedings.neurips.cc/paper_files/paper/2021/file/e143c01e314f7b950daca31188cb5d0f-Paper.pdf}
}

@misc{daliri2025coupling,
  author = {Daliri, Majid and Musco, Christopher and Suresh, Ananda Theertha},
  title = {Coupling without Communication and Drafter-Invariant Speculative Decoding},
  year = {2025},
  month = aug,
  howpublished = {\href{https://arxiv.org/abs/2408.07978v4}{arXiv:2408.07978v4}},
  doi = {10.48550/arXiv.2408.07978},
}

@misc{liu2026csvdecode,
  author = {Liu, Dong and Wang, Shu and Yu, Yanxuan and Wang, Haisheng and Lengerich, Ben},
  title = {{CSV-Decode}: Certifiable Sub-Vocabulary Decoding for Efficient Large Language Model Inference},
  year = {2026},
  month = jul,
  howpublished = {\href{https://arxiv.org/abs/2511.21702v2}{arXiv:2511.21702v2}},
  doi = {10.48550/arXiv.2511.21702},
}

@misc{khanbayov2026nested,
  author = {Khanbayov, Rasul and Kurban, Hasan},
  title = {Truncation Samplers Are Nested: Comparing Decoding Rules Is a Measurement Problem},
  year = {2026},
  month = oct,
  howpublished = {\href{https://arxiv.org/abs/2610.15570v1}{arXiv:2610.15570v1}},
}

@article{basch1999mobile,
  author = {Basch, Julien and Guibas, Leonidas J. and Hershberger, John},
  title = {Data Structures for Mobile Data},
  journal = {Journal of Algorithms},
  volume = {31},
  number = {1},
  pages = {1--28},
  year = {1999},
  doi = {10.1006/jagm.1998.0988},
  url = {https://graphics.stanford.edu/courses/cs268-16-fall/Notes/kinetic.pdf}
}

@article{holm1979simple,
  author = {Holm, Sture},
  title = {A Simple Sequentially Rejective Multiple Test Procedure},
  journal = {Scandinavian Journal of Statistics},
  year = {1979},
  volume = {6},
  number = {2},
  pages = {65--70},
  doi = {10.2307/4615733}
}

@misc{mausberg2026exactsampling,
  author = {Mausberg, Samuel},
  title = {Exact Sampling from Neural Networks: Depth, Attention, and Decoding},
  year = {2026},
  note = {Preprint, full version dated October 8, 2026},
  doi = {10.5281/zenodo.23249881},
  url = {https://sammausberg.com/research/papers/exact-sampling-networks}
}

@article{charnes1962fractional,
  author={Charnes, A. and Cooper, W. W.},
  title={Programming with Linear Fractional Functionals},
  journal={Naval Research Logistics Quarterly},
  volume={9}, number={3--4}, pages={181--186}, year={1962},
  doi={10.1002/nav.3800090303}
}
\end{document}